\documentclass[conference]{IEEEtran}
\usepackage{times}

\usepackage[numbers]{natbib}
\usepackage{multicol}
\usepackage[bookmarks=true]{hyperref}
\usepackage{amsmath}
\usepackage{amssymb}
\usepackage{amsfonts}
\usepackage{graphicx}
\usepackage{caption}
\usepackage{booktabs}
\usepackage{multirow}
\usepackage{float}
\usepackage[table]{xcolor}

\definecolor{darkred}{RGB}{139,0,0}
\newcommand{\projecturl}{https://extendbfm.github.io} 
\DeclareRobustCommand{\projectlink}{{\hypersetup{pdfborder={0 0 0}}\href{\projecturl}{\textcolor{darkred}{\projecturl}}}}

\begin{document}

\title{Extending Behavior Foundation Models for Interaction-Aware Humanoid Control\vspace{-0.3em}}


%
\author{
\authorblockN{\textbf{Kangning Yin$^{1,3,4,*}$\;
Weishuai Zeng$^{2,3,*}$\;
Xiang Zhuo$^{1,*}$\;
Qiang Zhang$^{5}$\;
Yang Li$^{1,3}$\;
Kailin Li$^{3}$}\\
\textbf{Dahua Lin$^{2}$\;
Ming Zhou$^{3\dagger}$\;
Weinan Zhang$^{1,3\dagger}$}}
\vspace{0.3em}
\authorblockA{$^{1}$Shanghai Jiao Tong University\; $^{2}$The Chinese University of Hong Kong\; $^{3}$Shanghai Artificial Intelligence Laboratory\\ $^{4}$Shanghai Innovation Institute\; $^{5}$University of Science and Technology of China}
\vspace{0.2em}
\authorblockA{$^{*}$Equal Contribution\; $^{\dagger}$Corresponding Author}
}

\makeatletter
\let\IEEEaftertitletext\@IEEESAVECMDIEEEaftertitletext
\makeatother
\IEEEaftertitletext{%
  \vspace{-2em}%
  \begin{center}
    \includegraphics[width=\textwidth]{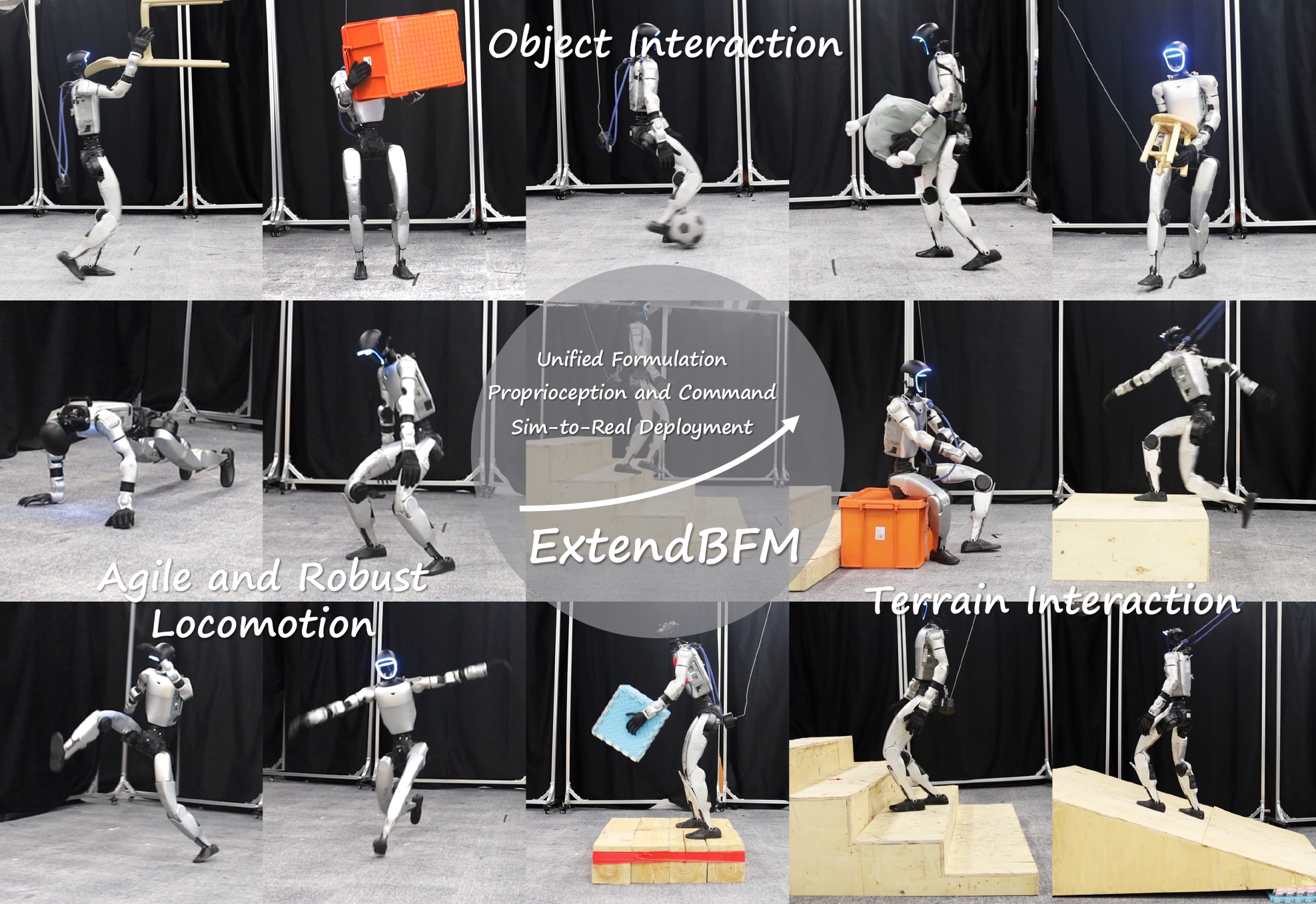}
     \captionof{figure}{\textbf{ExtendBFM} enables interaction-aware whole-body control of humanoid robots, exhibiting versatile real-world behaviors that span agile and robust locomotion, terrain interaction, and object interaction. Project website: \projectlink}
    \label{fig:teaser}
  \end{center}
  \vspace{-0.5em}%
}

\maketitle
\begin{abstract}
Humanoid control requires accurate responses to diverse commands, coordinated whole-body motion, and robust generalization across environments. 
Behavior Foundation Models (BFMs) have recently emerged as a promising paradigm for achieving these capabilities. 
By decoupling behavior learning from task specifications, BFMs enable large-scale pretraining of general humanoid controllers that respond reliably to diverse behavioral specifications. 
Despite their strong performance in locomotion, however, existing BFMs struggle to achieve comparable proficiency in interaction tasks. 
In this work, we present \textbf{ExtendBFM}, a novel pretraining framework that extends BFMs to interaction-aware humanoid control. 
First, we identify limitations in the existing pretraining paradigm and introduce a unified objective that jointly learns how the humanoid should satisfy kinematic constraints through coordinated whole-body motions and how the surrounding environment should evolve in response to the humanoid's behavior.
Second, we extend the current control interface with reference contact labels that convey when and where contact is expected without exposing the contacted entity, preserving a humanoid-centric formulation while providing sufficient expressiveness to capture diverse interaction patterns. 
Third, we conduct extensive experiments in simulation and the real world to validate the proposed unified paradigm and control interface design, and develop a deployment scheme that delineates the role of BFMs in sim-to-real transfer. Our method achieves superior performance across both locomotion and interaction tasks, establishing ExtendBFM as a promising step toward general-purpose humanoid whole-body control.
\end{abstract}

\IEEEpeerreviewmaketitle

\section{Introduction}
\label{sec:introduction}

Recent years have witnessed substantial progress in general-purpose humanoid whole-body control.
This progress is driven by a shift from task-specific controllers~\cite{radosavovic2024humanoid, xue2025unified, huang2025standing, ben2025homie} to Behavior Foundation Models (BFMs)~\cite{tirinzoni2025zero, he2025hover, zeng2025bfm, li2025bfmzero, luo2025sonic, zeng2026scalebfm}.
A BFM is a large-scale pretrained controller that responds robustly and versatilely to diverse behavior specifications.
Most BFMs adopt motion tracking~\cite{peng2018deepmimic, luo2023phc, cheng2024exbody, he2024h2o, he2024omnih2o, fu2024humanplus, ji2024exbody2, chen2025gmt, yin2026unitracker, liao2025beyondmimic, ze2025twist, ze2025twist2, li2025clone} as a unified paradigm for learning behaviors from large corpora of retargeted human motion.
They achieve strong expressiveness and robustness across diverse locomotion scenarios~\cite{he2025asap, xie2025kungfubot, luo2025sonic, zeng2026scalebfm}.

Despite this success, existing BFMs often fall short in interaction-centric settings, such as traversing uneven terrain or carrying diverse objects.
In locomotion, commands mainly specify the robot's target poses and assume flat ground and unobstructed space.
Interaction breaks this assumption, as the controller must account for the coupled dynamics of the robot and its surroundings.
Its control interface must also remain steerable and generalize through transferable interaction patterns rather than an exhaustive enumeration of tasks.
Such settings have so far been addressed mainly by specialized controllers.
Perceptive controllers traverse terrain~\cite{zhuang2024parkour, zhuang2026deep, pmt, nexus, vibe}, and other policies are trained for particular scene- or object-interaction tasks~\cite{wang2025physhsi, allshire2025videomimic, weng2025hdmi, wang2026humanx, yang2025omniretarget, zhao2025resmimic, zhang2026falcon, he2026ultra, omnicontact}.
These controllers typically rely on task-specific observations, rewards, or fine-tuning.

To address these challenges, we first revisit the motion-tracking paradigm. Its objective measures only how closely the robot follows a reference motion and does not account for how the environment evolves in response to the robot's behavior. In contrast, physics-based character animation rewards the outcome of an interaction, such as object motion and contact, alongside body motion~\cite{hassan2023interphys, xiao2024unihsi, pan2025tokenhsi, wang2023physhoi, wang2025skillmimic, xu2025intermimic, luo2024omnigrasp, gao2024coohoi}. This motivates us to extend the tracking formulation to the system level, so that it encompasses both the humanoid and its surroundings. Besides, kinematic targets alone are also ambiguous: the same targets may describe a box-carrying gesture performed without an object or the act of carrying a physical box. A control interface that cannot distinguish between these cases leaves the intended interaction underspecified. Accordingly, we extend the control interface beyond kinematic targets to explicitly convey interaction intent.


To this end, we propose \textbf{ExtendBFM}, a novel pretraining framework that extends existing BFMs to interaction-aware humanoid control (Fig.~\ref{fig:teaser}). First, we adopt point sets as an identity-agnostic common primitive, so that the same tracking terms apply naturally to both the humanoid and its surroundings. Second, we introduce target contact labels, a humanoid-centric and task-agnostic representation that specifies when and where selected body links should make contact, thereby resolving the ambiguity of kinematics-only control interfaces across diverse behaviors. Third, we conduct extensive experiments in simulation and the real world to validate the proposed unified formulation, our choices of proprioceptive inputs and control interface in interaction-aware settings, and the sim-to-real deployment scheme of the resulting BFM. In this scheme, we delineate the role of our BFM as a low-level controller and demonstrate how to steer it with control commands derived under diverse task configurations, including reference motion replay, human teleoperation, and integration with a high-level planning module that operates without root localization. 

Our model achieves success rates of $98.8\%$, $98.5\%$, and $63.6\%$ on locomotion, terrain interaction, and object interaction, respectively. It matches the strongest BFM~\cite{zeng2026scalebfm} on locomotion and outperforms all baselines on the interaction task suites, including perceptive controllers~\cite{pmt, nexus, vibe} and an interaction controller that observes the object state~\cite{omnicontact}, demonstrating its robustness and expressiveness for interaction-aware humanoid control. Following the proposed sim-to-real deployment scheme, we further integrate our controller with a flow-matching-based planner~\cite{lipman2023flow} for terrain interaction, where accuracy takes priority over motion style. The overall system completes $75.7\%$ of closed-loop terrain episodes without a single fall, and this performance transfers to a real Unitree G1. In summary, our contributions are threefold:

\begin{itemize}
  \item We identify the motion-tracking pretraining objective as a key cause of the interaction gap in existing BFMs. To close this gap, we propose a unified point-set objective that captures both the humanoid's whole-body motion and the response of its surroundings.
  \item We design a humanoid-centric control interface that augments kinematic targets with target contact labels. These labels specify when and where contact should occur without exposing the contacted entity.
  \item We develop a deployment scheme that assigns the BFM solely to low-level execution. Experiments in simulation and on a real Unitree G1 show that a single controller acquires interaction capabilities without sacrificing locomotion proficiency.
\end{itemize}
\section{Related Work}
\label{sec:related_work}

\subsection{Humanoid Whole-Body Control}
\label{sec:rw_bfm}

Reinforcement learning (RL) with sim-to-real transfer has become the dominant approach to humanoid whole-body control.
Early controllers each learn a single skill with a dedicated reward, such as robust locomotion~\cite{radosavovic2024humanoid, xue2025unified}, standing up from diverse postures~\cite{huang2025standing}, or loco-manipulation under teleoperation~\cite{ben2025homie}.
Each new skill therefore requires new reward engineering.
Motion tracking, which originates in physics-based character animation~\cite{peng2018deepmimic, luo2023phc}, removes this burden by casting every skill as the imitation of a reference motion.
Early real-world trackers relaxed the objective to cope with actuation limits and the embodiment gap, for instance by tracking only the upper body under root velocity commands~\cite{cheng2024exbody} or a sparse set of keypoints for teleoperation~\cite{he2024h2o, he2024omnih2o, fu2024humanplus}.
General motion trackers now reproduce full-body references from large motion corpora on hardware~\cite{ji2024exbody2, chen2025gmt, yin2026unitracker, liao2025beyondmimic, any2track, humanoidgpt, holomotion}, extend to highly dynamic skills~\cite{he2025asap, xie2025kungfubot}, and serve as the low-level controller of teleoperation and data-collection systems~\cite{ze2025twist, ze2025twist2, li2025clone}.

BFMs go one step further and pretrain a single controller from which a broad family of behaviors can be elicited without task-specific retraining.
One line learns a promptable behavior space through unsupervised RL with forward-backward representations~\cite{touati2021learning, tirinzoni2025zero, li2025bfmzero}.
A second line builds on large-scale motion tracking and equips it with a flexible control interface.
HOVER~\cite{he2025hover} and BFM4Humanoid~\cite{zeng2025bfm} adopt masked conditioning~\cite{tessler2024maskedmimic} to accept partial specifications such as root velocities or keypoints, BeyondMimic~\cite{liao2025beyondmimic} composes objectives at test time through guided diffusion, and SONIC~\cite{luo2025sonic} and ScaleBFM~\cite{zeng2026scalebfm} scale motion data, model capacity, and on-policy experience.

Across these works, the training signal measures only how closely the robot follows a kinematic reference of itself, and the environment enters only as a source of disturbance.
The control interface likewise specifies where the body should be, but not whether it should touch or bear weight on its surroundings.
Perceptive variants add terrain perception from depth, height maps, or RGB images to a motion tracker~\cite{pmt, nexus, vibe}, which changes what the controller observes but not what it is trained to achieve.
The physical outcome of an interaction, such as whether a box is lifted, therefore lies outside the objective, and existing BFMs fall well short of their locomotion proficiency in interaction tasks (Table~\ref{tab:main}).
We retain the humanoid-centric interface that makes BFMs general, but change what the model is pretrained to optimize and what its interface conveys.

\subsection{Interaction-Aware Humanoid Control}
\label{sec:rw_interaction}

Physics-based character animation has long studied interaction in simulation.
Controllers for human--scene interaction~\cite{hassan2023interphys, xiao2024unihsi, pan2025tokenhsi} and human--object interaction~\cite{wang2023physhoi, wang2025skillmimic, xu2025intermimic, luo2024omnigrasp, gao2024coohoi} show that interaction succeeds when its outcome, such as object motion or contact, is supervised alongside the body.
However, these controllers typically observe the ground-truth state of the scene or object, which a real robot can obtain only through additional estimation, and they are not subject to the constraints of real hardware.

On real humanoids, terrain interaction has been addressed by perceptive controllers that traverse stairs, gaps, and obstacles from onboard depth~\cite{zhuang2024parkour, zhuang2026deep}, and by systems that sit, climb, and carry in real scenes~\cite{wang2025physhsi, allshire2025videomimic}.
These controllers couple control with a specific perception pipeline and cover a limited set of skills.
For object interaction, whole-body loco-manipulation has been learned from human videos~\cite{weng2025hdmi, wang2026humanx}, from interaction-preserving retargeted demonstrations~\cite{yang2025omniretarget}, through residual refinement of a general motion tracker~\cite{zhao2025resmimic}, with force-adaptive training for payload handling~\cite{zhang2026falcon}, and by chaining meta-skills through contact flow~\cite{omnicontact}, while ULTRA~\cite{he2026ultra} unifies multimodal commands for autonomous loco-manipulation.
These methods typically rely on object observations, object-specific rewards, or task-specific fine-tuning, and each targets a single interaction category.
They therefore remain specialists rather than general controllers.

In contrast, we treat locomotion, terrain interaction, and object interaction as one pretraining problem.
A single controller is trained on all three with a shared objective defined on both the robot and its surroundings, and its interface conveys interaction through contact labels rather than the object state.

\section{Method}
\label{sec:method}

This section presents ExtendBFM.
We first formulate interaction-aware BFM pretraining and identify the proxy task that supervises it (Sec.~\ref{sec:formulation}).
We then describe the learning paradigm, including the unified point-set objective, the proprioceptive state, the control interface, and the reward (Sec.~\ref{sec:paradigm}), followed by the training data spanning locomotion, terrain interaction, and object interaction together with the adaptive sampling scheme (Sec.~\ref{sec:data}).
Finally, we present the model architecture (Sec.~\ref{sec:architecture}).

\subsection{Problem Formulation}
\label{sec:formulation}

We model humanoid control as a Markov decision process (MDP) $\mathcal{M} = \langle \mathcal{S}, \mathcal{A}, \mathcal{T}, \mathcal{R}, \gamma \rangle$, with state space $\mathcal{S}$, action space $\mathcal{A}$, transition dynamics $\mathcal{T}$, reward function $\mathcal{R}$, and discount factor $\gamma$.
At each step $t$, the state $\mathbf{s}_t = (\mathbf{s}^{p}_t, \mathbf{s}^{g}_t) \in \mathcal{S}$ consists of a physical state $\mathbf{s}^{p}_t$ and a goal state $\mathbf{s}^{g}_t$ that specifies the control objective.
The action $\mathbf{a}_t \in \mathcal{A} \subset \mathbb{R}^{29}$ specifies target joint positions of the Unitree G1, which are tracked by joint-level PD controllers.

Prior BFMs~\cite{zeng2025bfm, zeng2026scalebfm} take $\mathbf{s}^{p}_t$ to be the proprioceptive state of the humanoid alone and define a behavior as a trajectory of these states and actions.
This definition is sufficient when the humanoid only needs to govern its own body, but it is incomplete for interaction: two executions with identical body trajectories may leave a box on the floor or in the robot's arms.
We therefore extend $\mathbf{s}^{p}_t$ to the system level, so that it comprises two components,
\begin{equation}
  \mathbf{s}^{p}_t \triangleq \big(\mathbf{s}^{h}_t, \mathbf{s}^{e}_t\big),
  \label{eq:system_state}
\end{equation}
where $\mathbf{s}^{h}_t$ is the proprioceptive state of the humanoid and $\mathbf{s}^{e}_t$ is the state of the surroundings that the humanoid acts upon.
In object interaction, $\mathbf{s}^{e}_t$ is the pose and velocity of the movable object, and it is empty otherwise.
Static terrain is not included in $\mathbf{s}^{e}_t$ since the robot cannot alter it.
Following~\cite{zeng2026scalebfm}, a behavior is a trajectory of physical states and actions,
\begin{equation}
  \mathbf{B} \triangleq \big(\mathbf{s}^{p}_0, \mathbf{a}_0, \mathbf{s}^{p}_1, \mathbf{a}_1, \dots, \mathbf{s}^{p}_{T-1}, \mathbf{a}_{T-1}, \mathbf{s}^{p}_T\big),
  \label{eq:behavior}
\end{equation}
which now records both how the humanoid moves and how its surroundings respond.
Goal states are excluded from $\mathbf{B}$, since they are external specifications that guide the behavior rather than part of it.

BFM pretraining is then cast as goal-conditioned reinforcement learning,
\begin{equation}
  \begin{aligned}
  &\max_{\theta} \; \mathbb{E}_{\tau \sim p_{\theta}(\tau)} \Big[ \textstyle\sum_{t=0}^{T-1} \gamma^{t} r(\mathbf{s}_t, \mathbf{a}_t) \Big], \\
  &p_{\theta}(\tau) = p(\mathbf{s}_0) \textstyle\prod_{t=0}^{T-1} \mathcal{T}(\mathbf{s}_{t+1} \mid \mathbf{s}_t, \mathbf{a}_t)\, \pi_{\theta}(\mathbf{a}_t \mid \mathbf{s}^{h}_t, \mathbf{s}^{g}_t),
  \end{aligned}
  \label{eq:objective}
\end{equation}
where $\tau$ is the trajectory induced by the policy $\pi_{\theta}$, and the transition $\mathcal{T}$ evolves the surroundings jointly with the humanoid through physical contact.

Two requirements follow from this formulation.
First, the reward $r(\mathbf{s}_t, \mathbf{a}_t)$ must depend on the full physical state, including $\mathbf{s}^{e}_t$, so that the policy is rewarded for the outcome of an interaction rather than for the body configuration that would nominally produce it.
Second, the policy is conditioned only on the humanoid component $\mathbf{s}^{h}_t$ and the goal state $\mathbf{s}^{g}_t$: neither its proprioception nor its control interface contains $\mathbf{s}^{e}_t$.
This keeps the model agnostic to object identity and geometry, preserves the control interface shared with locomotion, and avoids dependence on object pose estimation at deployment.
We realize both requirements through motion tracking, where the reference is a human demonstration retargeted to the robot together with the accompanying trajectory of the surroundings, and we optimize Eq.~\eqref{eq:objective} with PPO~\cite{schulman2017proximal}.

\subsection{Learning Paradigm}
\label{sec:paradigm}

\textbf{Unified Point-Set Representation.}
Existing tracking-based BFMs measure tracking quality through per-link position, orientation, and velocity errors of the humanoid~\cite{zeng2025bfm, liao2025beyondmimic, zeng2026scalebfm}.
Such link-wise terms do not extend naturally to the surroundings, whose geometry and scale differ from those of robot links.
We instead represent the humanoid and the manipulated object with a common primitive, a set of points rigidly attached to each body.
For the humanoid, we sample $8$ points on the surface of each of $14$ tracked links, yielding $112$ robot points. For each object, we sample $32$ points on its surface.
In both cases, points are obtained by area-weighted sampling on the body mesh followed by farthest-point sampling, and are expressed in the body frame.
Given the world-frame pose $(\mathbf{x}_b, \mathbf{R}_b)$, linear velocity $\mathbf{v}_b$ at the center of mass $\mathbf{c}_b$, and angular velocity $\boldsymbol{\omega}_b$ of a rigid body $b$, the state of its $k$-th point with local coordinate $\boldsymbol{\ell}_{b,k}$ is
\begin{equation}
  \mathbf{p}_{b,k} = \mathbf{x}_b + \mathbf{R}_b \boldsymbol{\ell}_{b,k}, \qquad
  \dot{\mathbf{p}}_{b,k} = \mathbf{v}_b + \boldsymbol{\omega}_b \times \mathbf{R}_b \big(\boldsymbol{\ell}_{b,k} - \mathbf{c}_b\big),
  \label{eq:point_state}
\end{equation}
and each point additionally inherits the orientation $\mathbf{R}_b$ and angular velocity $\boldsymbol{\omega}_b$ of its body.
The active point set $\mathcal{P}_t$ contains all robot points and, in object interaction, all object points.
All point states are computed in the global frame, so that the representation captures both the whole-body configuration and the placement of the humanoid and the object in the world.
Notably, the object points are evaluated on the object as physically simulated, not as prescribed by the reference: the object is initialized from the reference state only at reset and thereafter moves solely in response to contact with the robot and gravity.
Consequently, the tracking error of the object points directly measures whether the humanoid has produced the intended effect on its surroundings.

\textbf{Proprioceptive State Design.}
We adopt an asymmetric actor-critic scheme.
The actor receives the proprioceptive state $\mathbf{s}^{h}_t = (\mathbf{g}_t, \boldsymbol{\omega}^{\mathrm{root}}_t, \mathbf{q}_t, \dot{\mathbf{q}}_t)$, consisting of the projected gravity, the base angular velocity, the joint positions relative to the default pose, and the joint velocities, all of which are available from onboard sensing.
The critic receives the privileged state $\hat{\mathbf{s}}^{h}_t$, which further includes the pelvis height and the positions, orientations, and linear and angular velocities of all tracked links, expressed in the heading frame of the robot.
Both are provided over a history of $10$ steps together with the corresponding past actions.
Importantly, the actor does not observe the object, nor do we provide egocentric depth in the final model: interaction-relevant context reaches the policy only through the control interface described next, which preserves a humanoid-centric formulation.

\textbf{Control Interface Design.}
The goal state consists of a kinematic reference of the humanoid augmented with reference contacts.
For the kinematic component, we take the reference positions and orientations of $15$ links, namely the pelvis, hips, knees, ankles, torso, head camera, shoulders, elbows, and wrists, at future offsets $\{0, 1, \dots, 5\}$ (i.e., up to $0.1$\,s ahead).
For each link and offset, the actor receives the target position and orientation expressed in the current pelvis frame of the robot, together with their differences from the corresponding current link pose.
To support control through partial specifications, we apply a link-wise binary mask $\mathbf{m}$ to the kinematic target, $\mathbf{s}^{g,\mathrm{kin}}_t = (\mathbf{x}_t \odot \mathbf{m}, \mathbf{m})$, where $\mathbf{m}$ is drawn uniformly at each reset from two modes: \emph{WholeBody-15}, which exposes all $15$ links, and \emph{Sparse-6}, which exposes only the pelvis, ankles, head, and wrists.
For the contact component, we annotate each reference frame with binary contact labels $\mathbf{c}_t \in \{0,1\}^5$ for five end-effector regions, the pelvis, the left and right wrists, and the left and right feet, where a region is labeled as in contact if it touches the ground, the terrain, or the object in the reference.
The labeling procedure is detailed in Appendix~\ref{app:implementation}.
These labels inform the policy \emph{when} and \emph{where} contact is expected, e.g., when the hands should engage a box or when the pelvis should settle onto a seat, without exposing the identity, geometry, or pose of the contacted entity.
We pair the labels with a validity mask $\mathbf{u}_t \in \{0,1\}^5$ that marks frames beyond the end of the reference as unknown, and disable the contact input altogether for locomotion clips, whose references carry no annotation.
The actor goal is thus $\mathbf{s}^{g}_t = \{(\mathbf{x}_{t+i} \odot \mathbf{m}, \mathbf{m}, \mathbf{c}_{t+i} \odot \mathbf{u}_{t+i}, \mathbf{u}_{t+i})\}_{i=0}^{5}$.
The critic receives the unmasked kinematic targets together with reference velocity differences and the same contact input over the offsets $\{0,1,2,4,8,16,32\}$.

\textbf{Reward Design.}
The reward combines point-set tracking terms, a pelvis height term, regularization penalties, and a survival bonus.
For each point quantity $k \in \{\mathrm{pos}, \mathrm{rot}, \mathrm{vel}, \mathrm{ang}\}$, we compute the mean squared error over the active point set,
\begin{equation}
  \epsilon^{k}_t = \frac{1}{|\mathcal{P}_t|} \sum_{j \in \mathcal{P}_t} d_k\big(\mathbf{z}^{k}_{j,t}, \hat{\mathbf{z}}^{k}_{j,t}\big)^2, \qquad
  r^{k}_t = \exp\!\big(-\epsilon^{k}_t / \sigma_k^2\big),
  \label{eq:point_reward}
\end{equation}
where $\mathbf{z}^{k}_{j,t}$ and $\hat{\mathbf{z}}^{k}_{j,t}$ denote the simulated and reference states of point $j$, $d_k$ is the Euclidean distance for positions and velocities and the geodesic distance for orientations, and $\sigma_{\mathrm{pos}}{=}0.3$, $\sigma_{\mathrm{rot}}{=}0.4$, $\sigma_{\mathrm{vel}}{=}1.0$, and $\sigma_{\mathrm{ang}}{=}3.14$.
Because robot and object points enter the same average, a single set of terms evaluates locomotion, terrain interaction, and object interaction alike, and no task-specific object reward is required.
Moreover, all quantities are defined in the global frame, so that the humanoid is rewarded for reproducing the integrated whole-body trajectory rather than a root-relative pose.
The regularization terms penalize action rate, joint-limit violation, foot slip, and ankle acceleration. The full specification is given in Appendix~\ref{app:implementation}.

\textbf{Domain Randomization.}
To facilitate sim-to-real transfer, we randomize the friction and restitution of the robot links, the default joint positions, the torso center of mass, and the wrist masses, and apply random velocity perturbations to the base every $1$--$3$\,s.
For object interaction, we additionally scale the mass and inertia of each object by a factor drawn from $[0.8, 1.2]$ and randomize its static and dynamic friction within $[0.5, 1.3]$ and $[0.3, 1.1]$, respectively, so that the policy cannot rely on a single object dynamics model.
Observation noise is added to all actor inputs.
Detailed ranges are listed in Appendix~\ref{app:implementation}.

\subsection{Training Data}
\label{sec:data}

\begin{figure*}[t]
  \centering
  \includegraphics[width=\textwidth]{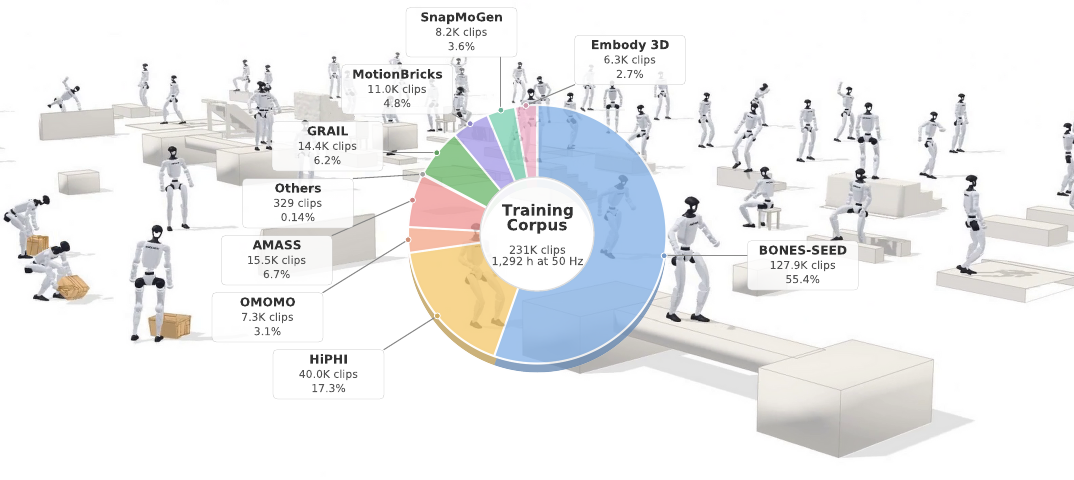}
  \caption{Composition of the training corpus by number of clips. GRAIL and MotionBricks provide terrain interaction, HiPHI and OMOMO also provide object interaction, and their slices count a motion once in each category in which it is used. Others comprises FineDance, GRAB, OmniRetarget, and LAFAN1 with $167$, $84$, $41$, and $37$ clips, respectively. The background shows simulation rollouts of ExtendBFM on locomotion, terrain interaction, and object interaction.}
  \label{fig:corpus}
\end{figure*}

\textbf{Motion Corpus.}
Our training corpus comprises $231{,}000$ reference clips totaling about $1{,}292$ hours at $50$\,Hz, together with a held-out validation set of $25{,}109$ clips, and spans three task categories (Fig.~\ref{fig:corpus}).
(i) \emph{Locomotion}: $195{,}180$ clips ($1{,}077$\,h) of whole-body motion on flat ground, drawn from BONES-SEED~\cite{bones2026seed}, HiPHI~\cite{ji2026hiphi}, AMASS~\cite{mahmood2019amass}, SnapMoGen~\cite{guo2025snapmogen}, Embody~3D~\cite{mclean2025embody3d}, OMOMO~\cite{li2023omomo}, FineDance~\cite{li2023finedance}, GRAB~\cite{taheri2020grab}, and LAFAN1~\cite{harvey2020robust}.
(ii) \emph{Terrain interaction}: $25{,}395$ clips ($63$\,h) involving terrain, comprising stair ascent and descent, slopes, and curbs from GRAIL~\cite{xie2026grail}, motions generated with MotionBricks~\cite{wang2026motionbricks} (beam walking, ducking, hopping, vaulting, sit-to-stand transitions, and dashing), and a small set of robot-terrain clips from OmniRetarget~\cite{yang2025omniretarget}.
(iii) \emph{Object interaction}: $10{,}425$ clips ($152$\,h) from HiPHI~\cite{ji2026hiphi} and OMOMO~\cite{li2023omomo}, in which the humanoid carries, lifts, and moves objects, each paired with the object trajectory and a collision model of the object.
The same motions also appear in the locomotion category without the object, for $8{,}475$ of the $8{,}481$ HiPHI clips and all $1{,}944$ OMOMO clips, so that the policy learns them both as body motion and as object interaction.
All motions are retargeted to the Unitree G1, and left-right mirroring is applied to a subset of clips for augmentation.
For object interaction, we discard references that are not physically reproducible, retaining clips that pass manual review or are successfully tracked by an intermediate policy.

\textbf{Scene Instantiation.}
Each parallel environment is assigned a single reference clip and its surroundings.
For terrain interaction, the terrain mesh associated with the clip is instantiated as static collision geometry. For object interaction, the object is instantiated as a dynamic rigid body with its own collision shape, and locomotion clips use flat ground.
All three categories are trained jointly within a single policy and share the same objective, observation, and network.

\textbf{Early Termination and Reference State Initialization.}
An episode terminates when any active point, including object points in object interaction, deviates from its reference by more than $0.5$\,m.
At reset, the robot and the object are initialized from the reference state at the current phase~\cite{peng2018deepmimic}, with small perturbations applied to the robot's root pose, root velocity, and joint positions.
After a failure, the episode resumes from the subsequent frame of the same clip, so that hard segments are revisited rather than skipped.

\textbf{Adaptive Sampling.}
Interaction clips are both scarcer and harder than locomotion clips, so uniform sampling allocates most experience to behaviors the policy already masters.
We adopt a success-discounted sampling scheme that is updated in rounds.
Each training clip $i$ starts with weight $w_i = 1$.
At the start of each round, all parallel environments are assigned clips sampled in proportion to $w_i$, and the policy is trained for $N = 1000$ PPO iterations.
At the end of the round, every training clip is evaluated deterministically from its first frame with the whole-body mode, and a clip is deemed failed if the mean position error over its active points exceeds $0.5$\,m at any frame.
The weights are then updated as
\begin{equation}
  w_i \leftarrow \operatorname{clip}\!\Big( w_i \cdot \beta^{\,N (1 - 2 f_i)},\; w_{\min},\; w_{\max} \Big),
  \label{eq:adaptive_sampling}
\end{equation}
where $f_i \in \{0, 1\}$ indicates failure, $\beta = 0.999$, $w_{\min} = 0.03$, and $w_{\max} = 1$.
Each round thus multiplies the weight of a failed clip by $\beta^{-N} \approx 2.72$ and that of a successful clip by $\beta^{N} \approx 0.37$, concentrating experience on unresolved behaviors while retaining a floor of exposure to mastered ones.

\subsection{Model Architecture}
\label{sec:architecture}

We adopt the Humanoid Transformer architecture~\cite{zeng2026scalebfm} and extend its goal tokenizer to accommodate reference contacts.
The proprioceptive states and past actions over the $10$-step history are embedded by modality-specific linear tokenizers and interleaved into a context sequence, which is followed by a learnable readout token.
Each reference frame at a future offset is encoded into a single goal token by a shared linear tokenizer applied to the concatenation of its masked kinematic target, mode indicator, contact labels, and validity mask. The kinematic and contact information of a frame is thus fused at the token level, rather than processed by separate branches.
Each transformer block applies self-attention over the context and readout tokens, with rotary position embeddings~\cite{su2024roformer}, followed by cross-attention to the goal tokens and a SwiGLU feed-forward layer~\cite{shazeer2020glu}, with RMSNorm~\cite{zhang2019root} applied before each sublayer and to the goal tokens.
Context tokens are prevented from attending to the readout token, whose final embedding is projected to the mean of a Gaussian action distribution with a learned, state-independent standard deviation.
The actor and the critic use separate networks of the same architecture, each with $4$ layers, $4$ attention heads, and an embedding dimension of $256$, resulting in approximately $3.0$M parameters per network.
The policy is trained with PPO on $64$ GPUs with $2{,}048$ environments each, collecting about $8.4$M transitions per iteration. Further details are provided in Appendix~\ref{app:implementation}.

\providecommand{\expTODO}[1]{\textcolor{red}{[TODO: #1]}}

\section{Experiments}
\label{sec:experiments}

Existing controllers track body motion accurately but handle interaction poorly.
ExtendBFM extends the motion-tracking paradigm to model the effect of the body on its surroundings, while remaining humanoid-centric and task-independent.
Using a shared evaluation protocol (Sec.~\ref{sec:exp_setup}), we answer four questions.
First, does a single humanoid-centric controller extend to terrain and object interaction while preserving the locomotion of existing BFMs (Sec.~\ref{sec:exp_main})?
Second, does this capability come from modeling the effect on the surroundings rather than from tracking the body alone (Sec.~\ref{sec:exp_main})?
Third, can the control interface express interaction and steer the controller without exposing the state of the object (Sec.~\ref{sec:exp_interface})?
Fourth, how is the same controller used for different tasks, either by replaying a demonstration or by generating the specification with a high-level module (Sec.~\ref{sec:exp_deploy})?

\subsection{Experimental Setup}
\label{sec:exp_setup}

\textbf{Evaluation Protocol.}
All controllers are evaluated with a shared sim-to-sim evaluator in MuJoCo~\cite{todorov2012mujoco}, which differs from the simulator used for training.
Physics is simulated at $1$\,kHz, and every controller is queried at $50$\,Hz.
Joint-level PD control is applied at every physics step, using the stiffness and damping with which each method was trained.
All methods control the same Unitree G1 model.
For each method we use a single publicly released checkpoint across all three suites, without suite-specific finetuning or high-level planners, and convert the reference into the native interface of the method while preserving its observation history, action scaling, and PD gains.
Each episode is initialized from the first frame of the reference, including the root and joint velocities and, for object interaction, the object pose and velocity, and the entire clip is executed without early termination, so that a method cannot benefit from failing early.
Objects are simulated as free rigid bodies with convex collision shapes, and terrain meshes are instantiated as static collision geometry.

\textbf{Evaluation Suites.}
We construct three suites that share this protocol (Table~\ref{tab:suites}).
\emph{Locomotion} contains $10{,}000$ clips from BONES-SEED~\cite{bones2026seed} covering expressive, dynamic, and ground-contact motions on flat ground.
\emph{Terrain} contains $1{,}371$ environment-aligned motion--terrain pairs from the held-out validation split, comprising stair ascent and descent, curbs, slopes, and robot-terrain clips.
\emph{Object} contains the $365$ whole-body box-carrying clips of the OmniRetarget~\cite{yang2025omniretarget} test split, retargeted to the G1 and paired with the reference box trajectory.
None of these clips is used for training, since our object-interaction data come only from HiPHI and OMOMO.
The box is simulated as in OmniRetarget, with its mesh, a density of $50$\,kg/m$^3$ ($1.68$\,kg), and a friction coefficient of $1$.
Since the clips carry no contact annotation, we derive the contact labels with the same rule as for the other suites by placing the robot and the box at their reference poses in every frame.
The Terrain validation split holds out entire motion families, so no clip of a validation family is seen during training.

\begin{table}[t]
  \centering
  \caption{Evaluation suites.}
  \label{tab:suites}
  \small
  \begin{tabular}{lrrl}
    \toprule
    Suite & Clips & Hours & Content \\
    \midrule
    Locomotion & $10{,}000$ & $19.9$ & expressive, dynamic \\
    Terrain & $1{,}371$  & $3.8$  & stairs, curbs, slopes \\
    Object  & $365$      & $0.6$  & box carrying \\
    \bottomrule
  \end{tabular}
\end{table}

\textbf{Baselines.}
We compare against $12$ controllers with public G1 checkpoints, grouped by design target.
\emph{General motion trackers}: GMT~\cite{chen2025gmt}, TWIST~\cite{ze2025twist}, Any2Track~\cite{any2track}, Humanoid-GPT~\cite{humanoidgpt}, and HoloMotion~\cite{holomotion}.
\emph{Behavior foundation models}: SONIC~\cite{luo2025sonic}, ScaleBFM~\cite{zeng2026scalebfm}, and BFM-Zero~\cite{li2025bfmzero}.
\emph{Perceptive controllers}: Perceptive BFM~\cite{pmt}, NEXUS~\cite{nexus}, and ViBe~\cite{vibe}.
\emph{Interaction controllers}: OmniContact~\cite{omnicontact}.
Inputs beyond proprioception and the kinematic reference are listed explicitly in Table~\ref{tab:main}.
The perceptive controllers add terrain perception to a motion tracker. In our protocol, they receive the same environment-aligned reference as all other methods, so that the main table measures the execution of a given reference.
For ViBe we use its released perceptive-walking checkpoint (PerLoco-Grail) with RGB images rendered in the evaluator from its torso-mounted camera.
OmniContact receives the object state and its contact-phase input from the reference contact labels, and is evaluated on the Object suite only, since it is designed for object interaction.
The interface of each baseline is detailed in Appendix~\ref{app:evaluation}.

\textbf{Metrics.}
\emph{Success rate} (SR) counts a clip as successful if the global mean per-link position error over $14$ tracked links stays below $0.5$\,m in every frame.
On the Object suite, the hand--object contact must additionally follow the reference: a clip fails if, for either hand, the simulated contact state (defined below) disagrees with the reference label for $2$\,s in a row, so that accurate body tracking alone is insufficient.
Body tracking is measured over the same $14$ links by four errors.
G-MPKPE and G-MPKRE are the mean per-link position and rotation errors in the world frame, and thus capture drift of the whole body.
L-MPKPE and L-MPKRE are the corresponding errors after aligning the horizontal position and heading of the reference root with those of the robot, and thus capture the whole-body pose independent of global drift.
Rotation errors are geodesic distances between link orientations.
All errors are averaged over all frames and all clips.
\emph{Contact mismatch} $E_{\mathrm{con}}$ is the fraction of valid annotated frames and regions in which the simulated contact state of the pelvis, wrists, or feet disagrees with the reference label, where a region is in contact if its distance to the ground, terrain, or object is below $2.5$\,cm.

\subsection{Unified Formulation}
\label{sec:exp_main}

We first compare ExtendBFM with existing controllers on all three suites (Table~\ref{tab:main}) and examine whether its advantage on interaction comes from producing the intended effect on the surroundings rather than from tracking the body. We then isolate the contribution of the unified objective by retraining our policy with a conventional decomposed objective under identical data, interface, architecture, and training budget (Table~\ref{tab:objective_ablation}), and finally verify that locomotion is preserved.

\begin{table*}[t]
  \centering
  \caption{Comparison with existing controllers on the three evaluation suites. Each method is evaluated with a single checkpoint in the shared evaluator. The Inputs column lists what a method observes beyond proprioception and the kinematic reference: depth (D), a height map (H), an RGB image (RGB), contact labels (C), or the object state (O), with -- denoting none. SR and $E_{\mathrm{con}}$ are given in \%, position errors in cm, and rotation errors in rad. The best result in each column is shown in bold. N/A: OmniContact is designed for object interaction and is evaluated on the Object suite only.}
  \label{tab:main}
  \setlength{\tabcolsep}{3pt}
  \resizebox{\textwidth}{!}{%
  \begin{tabular}{ll ccccc ccccc cccccc}
    \toprule
    & & \multicolumn{5}{c}{Locomotion} & \multicolumn{5}{c}{Terrain} & \multicolumn{6}{c}{Object} \\
    \cmidrule(lr){3-7} \cmidrule(lr){8-12} \cmidrule(lr){13-18}
    Method & Inputs
    & SR$\uparrow$ & G-P$\downarrow$ & G-R$\downarrow$ & L-P$\downarrow$ & L-R$\downarrow$
    & SR$\uparrow$ & G-P$\downarrow$ & G-R$\downarrow$ & L-P$\downarrow$ & L-R$\downarrow$
    & SR$\uparrow$ & G-P$\downarrow$ & G-R$\downarrow$ & L-P$\downarrow$ & L-R$\downarrow$ & $E_{\mathrm{con}}\downarrow$ \\
    \midrule
    GMT~\cite{chen2025gmt}           & --   & 50.3 & 42.0 & 0.49 & 7.2 & 0.34 & 0.0 & 159.1 & 1.46 & 63.2 & 1.15 & 7.7 & 80.7 & 0.86 & 10.3 & 0.43 & 15.2 \\
    TWIST~\cite{ze2025twist}         & --   & 43.0 & 54.8 & 0.53 & 6.9 & 0.33 & 0.0 & 156.7 & 1.40 & 61.6 & 1.12 & 8.8 & 74.7 & 0.79 & 8.3 & 0.35 & 14.8 \\
    Any2Track~\cite{any2track}       & --   & 2.2 & 201.4 & 1.52 & 39.8 & 1.26 & 0.0 & 259.2 & 1.90 & 74.6 & 1.46 & 0.0 & 110.2 & 2.06 & 51.8 & 1.91 & 31.0 \\
    Humanoid-GPT~\cite{humanoidgpt}  & --   & 59.2 & 31.0 & 0.25 & 5.8 & 0.23 & 0.7 & 147.2 & 0.98 & 46.9 & 0.79 & 27.9 & 29.9 & 0.31 & 4.8 & 0.20 & 12.7 \\
    HoloMotion~\cite{holomotion}     & --   & 77.1 & 18.9 & 0.21 & 5.0 & 0.17 & 1.8 & 101.4 & 0.57 & 36.2 & 0.41 & 31.5 & 23.8 & 0.30 & 4.4 & 0.20 & 13.2 \\
    \midrule
    SONIC~\cite{luo2025sonic}        & --   & 90.1 & 13.1 & 0.18 & 4.3 & 0.17 & 2.4 & 101.0 & 0.65 & 41.1 & 0.63 & 28.8 & 29.7 & 0.25 & 5.6 & 0.23 & 13.1 \\
    BFM-Zero~\cite{li2025bfmzero}    & --   & 58.6 & 41.0 & 0.44 & 6.3 & 0.27 & 0.0 & 130.1 & 1.18 & 32.9 & 0.38 & 10.7 & 46.5 & 0.65 & 8.4 & 0.33 & 14.9 \\
    ScaleBFM~\cite{zeng2026scalebfm} & --   & \textbf{99.4} & \textbf{6.1} & \textbf{0.12} & 3.9 & 0.13 & 10.4 & 84.2 & 0.97 & 49.7 & 0.86 & 38.6 & \textbf{8.5} & \textbf{0.18} & 4.8 & 0.18 & 13.1 \\
    \midrule
    Perceptive BFM~\cite{pmt}        & H    & 1.3 & 164.5 & 1.52 & 33.7 & 1.16 & 0.0 & 177.8 & 1.57 & 65.4 & 1.33 & 0.3 & 124.8 & 1.80 & 49.1 & 1.64 & 34.2 \\
    NEXUS~\cite{nexus}               & D    & 91.2 & 12.2 & 0.13 & \textbf{3.5} & \textbf{0.12} & 7.7 & 126.1 & 0.52 & 32.2 & 0.44 & 35.3 & 21.6 & \textbf{0.18} & \textbf{3.9} & \textbf{0.15} & 12.4 \\
    ViBe~\cite{vibe}                 & RGB  & 58.6 & 37.5 & 0.39 & 8.9 & 0.38 & 54.3 & 32.7 & 0.20 & 11.5 & 0.19 & 13.4 & 70.1 & 0.81 & 20.0 & 0.78 & 18.0 \\
    OmniContact~\cite{omnicontact}   & O, C & N/A & N/A & N/A & N/A & N/A & N/A & N/A & N/A & N/A & N/A & 39.2 & 27.1 & 0.47 & 10.4 & 0.45 & 11.2 \\
    \midrule
    \textbf{ExtendBFM (Ours)}        & C    & 98.8 & 6.5 & 0.14 & 4.1 & 0.14 & \textbf{98.5} &\textbf{5.2} & \textbf{0.10} & \textbf{2.9} & \textbf{0.10} & \textbf{63.6} & 9.3 & 0.26 & 6.0 & 0.25 & \textbf{10.4} \\
    \bottomrule
  \end{tabular}}
  \vspace{2pt}
\end{table*}

\textbf{Capability coverage.}
Table~\ref{tab:main} shows that ExtendBFM is the only method that reaches a high success rate on all three suites with a single frozen checkpoint, namely $98.8\%$, $98.5\%$, and $63.6\%$ on Locomotion, Terrain, and Object.
Each baseline excels on at most one suite.
The general motion trackers and BFMs succeed on Locomotion, with ScaleBFM reaching $99.4\%$, but none of them exceeds $10.4\%$ on Terrain, although they receive the same environment-aligned reference.
Perception alone does not close this gap: NEXUS, which observes depth, reaches $91.2\%$ on Locomotion but $7.7\%$ on Terrain, and ViBe, the strongest baseline on Terrain with $54.3\%$, drops to $58.6\%$ on Locomotion and $13.4\%$ on Object.
On Terrain, ExtendBFM also keeps the global body error at $5.2$\,cm, whereas every baseline exceeds $32$\,cm.

\begin{figure}[t]
  \centering
  \includegraphics[width=\linewidth]{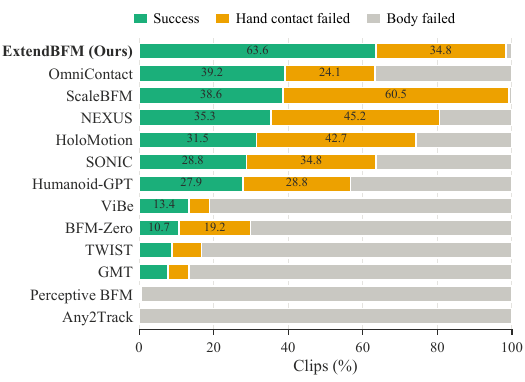}
  \caption{Outcome of the $365$ clips of the Object suite for each method, sorted by success rate. \emph{Success}: the body error stays below $0.5$\,m and no hand disagrees with its contact label for $2$\,s. \emph{Hand contact failed}: the body stays within $0.5$\,m, but a hand disagrees with its contact label for $2$\,s. \emph{Body failed}: the body error exceeds $0.5$\,m.}
  \label{fig:hoi_body_vs_obj}
\end{figure}

\textbf{Producing the intended effect.}
On the Object suite, ExtendBFM reaches a success rate of $63.6\%$, compared with $39.2\%$ for OmniContact, which is designed for object interaction and additionally observes the object state, and $38.6\%$ for the strongest BFM, ScaleBFM.
The gap does not come from body tracking.
ScaleBFM tracks the body as accurately as our policy, with a G-MPKPE of $8.5$ against $9.3$\,cm, and Fig.~\ref{fig:hoi_body_vs_obj} shows that the two methods keep the body within the threshold in $99.2\%$ and $98.4\%$ of the clips, respectively.
However, $60.5\%$ of ScaleBFM's clips then fail because a hand loses or misses contact with the box for $2$\,s, against $34.8\%$ for ours.
In other words, the baseline reproduces the body motion without making the intended contact with the box.
Among the clips whose body stays within the threshold, ExtendBFM succeeds in $64.6\%$, compared with $38.9\%$ for ScaleBFM.
ExtendBFM also has the lowest contact mismatch in Table~\ref{tab:main}, at $10.4\%$.

\textbf{Ablation on the pretraining objective.}
To test whether this advantage comes from the unified objective, we retrain ExtendBFM with a decomposed objective that tracks the humanoid and the object with separate rewards, as is common in interaction controllers.
The four point-set terms of Eq.~\eqref{eq:point_reward} are replaced by the corresponding body-tracking terms over the robot links, and object interaction is supervised by an additional reward on the object pose, $\exp(-\lVert\Delta\mathbf{p}\rVert^2/0.3^2)$ for its position and $\exp(-\Delta\theta^2/0.5^2)$ for its orientation, weighted $1$ and $0.5$ relative to a body term.
The tracking weights are rescaled so that their sum matches that of the unified objective.
All other components are unchanged, including the joint training on locomotion, terrain interaction, and object interaction, the contact labels of the control interface, domain randomization, point-based early termination, the architecture, and the training budget.

The unified objective performs better on all three suites (Table~\ref{tab:objective_ablation}).
With separate rewards, the success rate decreases from $98.8\%$ to $96.4\%$ on Locomotion and from $98.5\%$ to $96.1\%$ on Terrain, a drop of $2.4$ points on each, and from $63.6\%$ to $54.0\%$ on Object, a drop of $9.6$ points.
The tracking accuracy degrades as well, most clearly in orientation: the G-MPKRE roughly doubles on Locomotion, from $0.14$ to $0.29$\,rad, and more than triples on Terrain, from $0.10$ to $0.35$\,rad.
On Object, the decomposed objective disagrees more often with the contact labels, with a contact mismatch of $11.8\%$ against $10.4\%$, even though a dedicated reward supervises the object pose.
Evaluating the humanoid and the object with the same terms therefore improves object interaction without trading off locomotion or terrain interaction.

\begin{table}[t]
  \centering
  \caption{Ablation on the pretraining objective. Both variants share the data, control interface, architecture, and training budget. SR and contact mismatch in \%, G-MPKPE (G-P) in cm, G-MPKRE (G-R) in rad.}
  \label{tab:objective_ablation}
  \small
  \setlength{\tabcolsep}{2.5pt}
  \resizebox{\linewidth}{!}{%
  \begin{tabular}{l ccc ccc cccc}
    \toprule
    & \multicolumn{3}{c}{Locomotion} & \multicolumn{3}{c}{Terrain} & \multicolumn{4}{c}{Object} \\
    \cmidrule(lr){2-4} \cmidrule(lr){5-7} \cmidrule(lr){8-11}
    Objective & SR$\uparrow$ & G-P$\downarrow$ & G-R$\downarrow$ & SR$\uparrow$ & G-P$\downarrow$ & G-R$\downarrow$ & SR$\uparrow$ & G-P$\downarrow$ & G-R$\downarrow$ & $E_{\mathrm{con}}\downarrow$ \\
    \midrule
    Body + object reward & 96.4 & 8.1 & 0.29 & 96.1 & 6.9 & 0.35 & 54.0 & 10.7 &0.31 & 11.8 \\
    \midrule
    \textbf{Ours (unified)} & \textbf{98.8} & \textbf{6.5} & \textbf{0.14} & \textbf{98.5} & \textbf{5.2} & \textbf{0.10} & \textbf{63.6} & \textbf{9.3} & \textbf{0.26} & \textbf{10.4} \\
    \bottomrule
  \end{tabular}}
\end{table}

\textbf{Locomotion is preserved.}
Acquiring interaction capabilities does not compromise locomotion.
On Locomotion, ExtendBFM performs on par with ScaleBFM, the strongest BFM, with a success rate of $98.8\%$ against $99.4\%$, a G-MPKPE of $6.5$ against $6.1$\,cm, and an L-MPKPE of $4.1$ against $3.9$\,cm.
It outperforms all other baselines on Locomotion, including SONIC and NEXUS, which reach $90.1\%$ and $91.2\%$.

\begin{figure}[t]
  \centering

  \includegraphics[width=\linewidth]{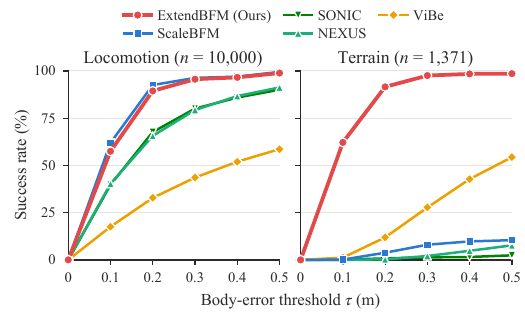}
  \caption{Success rate on Locomotion and Terrain as a function of the body-error threshold $\tau$. A clip succeeds if the global mean per-link position error stays below $\tau$ in every frame. Only the strongest baselines are shown, and all methods are given in Table~\ref{tab:threshold_sweep}. The Object suite is omitted because its success criterion also involves hand contact.}
  \label{fig:threshold_sweep}
\end{figure}

\textbf{Sensitivity to the success threshold.}
These conclusions do not depend on the choice of threshold (Fig.~\ref{fig:threshold_sweep}, with all methods in Table~\ref{tab:threshold_sweep}).
On Locomotion, ExtendBFM follows ScaleBFM at every threshold, with $89.4\%$ against $92.5\%$ at $\tau = 0.2$\,m, confirming that the interaction capabilities are acquired without degrading locomotion.
On Terrain, it already reaches $91.5\%$ at $\tau = 0.2$\,m, whereas the best baseline, ViBe, reaches $11.9\%$ at this threshold and $54.3\%$ even at $0.5$\,m.

\subsection{Control Interface}
\label{sec:exp_interface}
\label{sec:exp_ablation}

\begin{figure}[t]
  \centering
  \includegraphics[width=\linewidth]{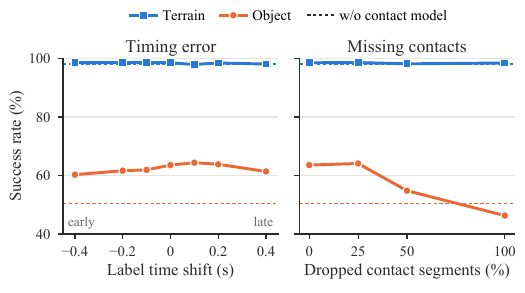}
  \caption{Success rate of ExtendBFM when the contact labels given to the policy are shifted in time (left) or have a fraction of their contact segments removed (right). Success is evaluated against the clean labels. Dashed lines: the model trained without contact labels (\emph{w/o contact} in Table~\ref{tab:ablation}).}
  \label{fig:contact_noise}
\end{figure}

ExtendBFM is humanoid-centric: it observes only proprioception and the behavior specification and receives no object state, so a task is determined by how the controller is steered rather than by the controller itself.
Its control interface specifies whole-body targets together with reference contact labels, which convey when and where contact is expected without naming the contacted entity.
We evaluate the contact labels with two questions: whether they improve the policy (Table~\ref{tab:ablation}) and whether they steer its interaction (Fig.~\ref{fig:contact_noise}).

\textbf{Ablation on the interface.}
We ablate the interaction-relevant context provided to the policy while keeping the objective, data, architecture, and training budget fixed (Table~\ref{tab:ablation}).
\emph{w/o contact} removes the reference contact labels from the control interface, and \emph{+ depth} additionally provides egocentric depth on terrain clips.
We further evaluate the same checkpoint under the two control modes of the interface, WholeBody-15 and Sparse-6.

\begin{table}[t]
  \centering
  \caption{Ablation on the control interface and the inputs of the policy. SR and contact mismatch in \%, G-MPKPE (G-P) in cm, G-MPKRE (G-R) in rad.}
  \label{tab:ablation}
  \small
  \setlength{\tabcolsep}{2.5pt}
  \resizebox{\linewidth}{!}{%
  \begin{tabular}{l ccc ccc cccc}
    \toprule
    & \multicolumn{3}{c}{Locomotion} & \multicolumn{3}{c}{Terrain} & \multicolumn{4}{c}{Object} \\
    \cmidrule(lr){2-4} \cmidrule(lr){5-7} \cmidrule(lr){8-11}
    Variant & SR$\uparrow$ & G-P$\downarrow$ & G-R$\downarrow$ & SR$\uparrow$ & G-P$\downarrow$ & G-R$\downarrow$ & SR$\uparrow$ & G-P$\downarrow$ & G-R$\downarrow$ & $E_{\mathrm{con}}\downarrow$ \\
    \midrule
    w/o contact    & 98.9 & 6.8 & \textbf{0.14} & 98.1 & 6.2 & 0.11 & 50.4 & 12.0 & 0.34 & 14.8 \\
    \textbf{Ours}  & 98.8 & \textbf{6.5} & \textbf{0.14} & \textbf{98.5} & \textbf{5.2} & \textbf{0.10} & 63.6 & \textbf{9.3} & \textbf{0.26} & \textbf{10.4} \\
    + depth        & \textbf{99.0} & 6.8 & \textbf{0.14} & 97.9 & 5.9 & \textbf{0.10} & 62.5 & 10.2 & 0.27 & 10.5 \\
    \midrule
    Ours, Sparse-6 & 98.9 & 6.8 & 0.17 & \textbf{98.5} & 5.8 & 0.11 & \textbf{64.7} & 9.5 & 0.27 & 10.5 \\
    \bottomrule
  \end{tabular}}
\end{table}
All three variants reach at least $97.9\%$ SR on Locomotion and Terrain.
Removing the contact labels lowers the success rate on both interaction suites: on Terrain from $98.5\%$ to $98.1\%$, with G-MPKPE rising from $5.2$ to $6.2$\,cm, and on Object from $63.6\%$ to $50.4\%$, with G-MPKPE rising from $9.3$ to $12.0$\,cm and the contact mismatch from $10.4\%$ to $14.8\%$.
Adding depth does not help either: on Terrain it lowers SR from $98.5\%$ to $97.9\%$ and increases G-MPKPE from $5.2$ to $5.9$\,cm, and on Object it lowers SR to $62.5\%$, which motivates dropping it from the final model. This is consistent with the humanoid-centric design, in which perceiving the surroundings is the task of the module that produces the specification (Sec.~\ref{sec:exp_deploy}).
Under Sparse-6, which specifies only the pelvis, the ankles, the head, and the wrists, the same checkpoint performs on par with WholeBody-15 on all three suites, with success rates of $98.9\%$, $98.5\%$, and $64.7\%$ and a G-MPKPE higher by at most $0.6$\,cm, so the interaction capabilities remain available from a sparse specification.

\textbf{Steering through contact labels.}
At deployment, the contact labels come from a planner or a demonstration and may be inaccurate.
We therefore corrupt the labels given to the policy, while success is still evaluated against the clean labels (Fig.~\ref{fig:contact_noise}).
Shifting all labels by up to $0.4$\,s earlier or later keeps the success rate on Object between $60.3\%$ and $64.4\%$, within $3.3$ points of the $63.6\%$ obtained with clean labels, and removing $25\%$ of the contact segments leaves it at $64.1\%$.
Removing $50\%$ of the segments lowers it to $54.8\%$, still above the $50.4\%$ of the model trained without contact labels, and removing all of them lowers it to $46.3\%$, below that model.
Because the removed frames remain marked as valid, the policy is explicitly commanded not to touch the box and follows this command, which shows that the contact labels steer its interaction (details in Appendix~\ref{app:evaluation}).
On Terrain, the success rate stays between $98.0\%$ and $98.7\%$ under all errors.

\subsection{Deployment}
\label{sec:exp_deploy}

The previous sections evaluate the controller itself. Here, we study how it is used for tasks.
In line with the humanoid-centric formulation (Sec.~\ref{sec:formulation}), the BFM only executes a behavior specification, and a task is defined by where the specification comes from.
We consider two sources.
In \emph{reference replay}, a retargeted human demonstration is aligned with the scene and streamed to the controller together with its contact labels, as in the evaluation above.
In \emph{closed-loop generation}, a high-level module perceives the scene and generates the specification online.
We use a flow-matching planner as the high-level module, although it could equally be a vision-language-action model, a world action model, or an agent.

\textbf{Planner.}
Every $0.2$\,s, the planner takes the last $1$\,s of proprioception and of egocentric depth from the head-mounted camera and generates the next $1$\,s of Sparse-6 targets together with the contact labels.
Consecutive plans are blended with real-time chunking~\cite{black2025rtc}.
Because the planner outputs a specification in the control interface, the BFM is used without modification.
We train one planner per terrain type on successful rollouts of the BFM in simulation (Appendix~\ref{app:planner}).
The planner receives no goal and infers where to go and when to stop from depth and the motion history alone.

\textbf{Evaluation.}
We evaluate the planners for stair ascent, stair descent, and slopes in closed loop in MuJoCo, each on $32$ held-out motions with $3$ seeds, i.e., $96$ episodes per terrain.
An episode succeeds if the robot reaches the end of the terrain and stands on it without falling or leaving the terrain (Appendix~\ref{app:planner_eval}).

\textbf{Results.}
Table~\ref{tab:planner_eval} shows that the planner and the unmodified BFM complete $83.3\%$ of the episodes on stair ascent, $81.2\%$ on stair descent, and $62.5\%$ on slopes, without a single fall.
A learned module can therefore drive the BFM online through the control interface alone.

\begin{table}[t]
  \centering
  \caption{Closed-loop evaluation of the flow-matching planner driving the pretrained BFM in simulation. Each terrain comprises $32$ held-out motions with $3$ seeds each, and the planner replans every $10$ control steps, i.e., every $0.2$\,s. SR is given as the mean and standard deviation over seeds, Fall as the fraction of episodes that end in a fall, and Time as the completion time of successful episodes.}
  \label{tab:planner_eval}
  \small
  \setlength{\tabcolsep}{5pt}
  \begin{tabular}{l c c c c}
    \toprule
    Terrain & Episodes & SR (\%)$\uparrow$ & Fall (\%)$\downarrow$ & Time (s) \\
    \midrule
    Stairs up   & $96$  & $83.3 \pm 1.5$ & $0.0$ & $9.4$ \\
    Stairs down & $96$  & $81.2 \pm 2.6$ & $0.0$ & $11.2$ \\
    Slope       & $96$  & $62.5 \pm 2.6$ & $0.0$ & $7.8$ \\
    \bottomrule
  \end{tabular}
\end{table}

\textbf{Inference strategy.}
A high-level module is typically slower than the controller.
We therefore vary how often the planner is queried, from every $2$ to every $20$ control steps, i.e., from $25$ to $2.5$\,Hz (Table~\ref{tab:replan}).
Across this $10\times$ range, the success rate stays between $72.2\%$ and $76.0\%$ and the fall rate stays below $1\%$.
Since each plan covers $1$\,s and consecutive plans are blended, the BFM keeps executing a consistent specification between queries.
The high-level module therefore does not need to run at the rate of the controller, which leaves room for slower modules such as large vision-language-action models.

\begin{table}[t]
  \centering
  \caption{Effect of the replanning interval $K$, given in control steps at $50$\,Hz, with all other settings as in Table~\ref{tab:planner_eval}, which corresponds to $K=10$. Results are averaged over the three terrains, with $288$ episodes per interval. SR is given as the mean and standard deviation over seeds, Fall as the fraction of episodes that end in a fall, and Time as the completion time of successful episodes.}
  \label{tab:replan}
  \small
  \setlength{\tabcolsep}{5pt}
  \begin{tabular}{c c c c c}
    \toprule
    Interval $K$ & Period (s) & SR (\%)$\uparrow$ & Fall (\%)$\downarrow$ & Time (s) \\
    \midrule
    $2$  & $0.04$ & $72.2 \pm 1.0$ & $0.3$ & $9.4$ \\
    $4$  & $0.08$ & $76.0 \pm 1.5$ & $0.0$ & $9.2$ \\
    $6$  & $0.12$ & $72.2 \pm 0.5$ & $0.3$ & $9.4$ \\
    $10$ (default) & $0.20$ & $75.7 \pm 1.8$ & $0.0$ & $9.5$ \\
    $15$ & $0.30$ & $74.3 \pm 3.0$ & $0.7$ & $9.2$ \\
    $20$ & $0.40$ & $75.7 \pm 3.0$ & $0.3$ & $9.3$ \\
    \bottomrule
  \end{tabular}
\end{table}

\textbf{Real-world deployment.}
We deploy ExtendBFM on a Unitree G1 (Fig.~\ref{fig:teaser}) with both sources of the behavior specification.
In reference replay, the demonstration is aligned with the physical scene. In closed-loop generation, the planner above generates the specification online from the head-mounted depth camera, replanning every $10$ control steps as in simulation, and streams it to the unmodified BFM.
With these two modes, ExtendBFM performs agile and robust locomotion, such as crawling, getting up, and kicking. It also interacts with terrain, by climbing stairs and slopes, stepping onto platforms, and sitting on a box, and with objects, by carrying boxes, stools, and bags, lifting a chair, and kicking a ball (Fig.~\ref{fig:teaser}).
The same frozen controller serves all of these tasks. Only the specification and its source differ between them, so task-specific behavior emerges from how the controller is steered.

\section{Conclusion}
\label{sec:conclusion}

We presented ExtendBFM, a pretraining framework that extends behavior foundation models from locomotion to interaction-aware humanoid control.
A unified point-set objective evaluates the humanoid and the object it acts upon with the same terms, a humanoid-centric control interface conveys when and where contact is expected without exposing the contacted entity, and a deployment scheme delegates perception and behavior selection to the source of the specification, either a replayed demonstration or a closed-loop flow-matching planner.
A single frozen controller reaches success rates of $98.8\%$, $98.5\%$, and $63.6\%$ on locomotion, terrain, and object interaction, matching the strongest BFM on locomotion and outperforming all baselines on interaction, and transfers to a Unitree G1.
In future work, we will extend the BFM to dexterous hands, so that interaction covers fine-grained manipulation in addition to whole-body contact, and enrich the control interface with force, so that a specification conveys not only when and where contact is expected but also how much force it should exert.



\bibliographystyle{plainnat}
\bibliography{references}

\appendix
\raggedbottom
\setcounter{topnumber}{4}
\setcounter{dbltopnumber}{4}
\renewcommand{\topfraction}{0.95}
\renewcommand{\dbltopfraction}{0.95}
\renewcommand{\floatpagefraction}{0.85}
\renewcommand{\dblfloatpagefraction}{0.85}
\renewcommand{\textfraction}{0.05}
\makeatletter
\setlength{\@dblfptop}{0pt}
\setlength{\@dblfpsep}{14pt plus 2pt}
\setlength{\@dblfpbot}{0pt plus 1fil}
\makeatother

\subsection{Implementation Details}
\label{app:implementation}

\begin{table*}[t]
  \centering
  \begin{minipage}[t]{0.49\textwidth}
    \centering
      \caption{Reward terms.}
      \label{tab:reward}
      \small
      \begin{tabular}{lcc}
        \toprule
        Term & Weight & Parameter \\
        \midrule
        Point position & $1.0$ & $\sigma = 0.3$ \\
        Point orientation & $1.0$ & $\sigma = 0.4$ \\
        Point linear velocity & $1.0$ & $\sigma = 1.0$ \\
        Point angular velocity & $1.0$ & $\sigma = 3.14$ \\
        Pelvis height & $0.5$ & $\sigma = 0.3$ \\
        Action rate & $-0.1$ & -- \\
        Joint position limit & $-10.0$ & -- \\
        Foot slip & $-0.1$ & contact force $> 1$\,N \\
        Ankle joint acceleration & $-2.5\times10^{-6}$ & -- \\
        Survival & $1.0$ & -- \\
        \bottomrule
      \end{tabular}
  \end{minipage}\hfill
  \begin{minipage}[t]{0.49\textwidth}
    \centering
      \caption{Domain randomization.}
      \label{tab:dr}
      \small
      \begin{tabular}{ll}
        \toprule
        Quantity & Range \\
        \midrule
        Robot static friction & $\mathcal{U}(0.3, 1.6)$ \\
        Robot dynamic friction & $\mathcal{U}(0.3, 1.2)$ \\
        Robot restitution & $\mathcal{U}(0.0, 0.5)$ \\
        Default joint position offset & $\mathcal{U}(-0.01, 0.01)$\,rad \\
        Torso CoM offset ($x$, $y$, $z$) & $\pm0.025$, $\pm0.05$, $\pm0.05$\,m \\
        Wrist added mass & $\mathcal{U}(0, 1.0)$\,kg \\
        Push interval & $1$--$3$\,s \\
        Push lin.\ vel.\ ($x$, $y$, $z$) & $\pm0.5$, $\pm0.5$, $\pm0.2$\,m/s \\
        Push ang.\ vel.\ (roll, pitch, yaw) & $\pm0.52$, $\pm0.52$, $\pm0.78$\,rad/s \\
        Object mass and inertia scale & $\mathcal{U}(0.8, 1.2)$ \\
        Object static friction & $\mathcal{U}(0.5, 1.3)$ \\
        Object dynamic friction & $\mathcal{U}(0.3, 1.1)$ \\
        \bottomrule
      \end{tabular}
  \end{minipage}
\end{table*}

\begin{table}[t]
  \centering
  \caption{PPO hyperparameters.}
  \label{tab:ppo}
  \small
  \begin{tabular}{lc}
    \toprule
    Hyperparameter & Value \\
    \midrule
    GPUs $\times$ environments per GPU & $64 \times 2048$ \\
    Steps per environment per iteration & $64$ \\
    Learning epochs & $2$ \\
    Mini-batches & $64$ \\
    Discount $\gamma$ / GAE $\lambda$ & $0.99$ / $0.95$ \\
    Clip ratio & $0.2$ \\
    Entropy coefficient & $0.005$ \\
    Value loss coefficient & $1.0$ \\
    Max gradient norm & $1.0$ \\
    Learning rate schedule & adaptive (target KL $0.01$) \\
    Initial actor / critic learning rate & $2\times10^{-5}$ / $1\times10^{-3}$ \\
    Initial action std & $0.8$ \\
    \bottomrule
  \end{tabular}
\end{table}

\textbf{Simulation and Control.}
The simulation runs at $200$\,Hz and the policy at $50$\,Hz, with a maximum episode length of $10$\,s.
Actions are added to the default joint configuration after per-joint scaling and tracked by PD controllers.

\textbf{Rewards.}
Table~\ref{tab:reward} lists all reward terms, and the reward at each step is their weighted sum.
The four point-set terms follow Eq.~\eqref{eq:point_reward}.
Each averages the squared error of one point quantity over the active point set $\mathcal{P}_t$, which contains the $112$ robot points and, in object interaction, the $32$ object points as well, and maps the average to $(0, 1]$ with a Gaussian kernel of width $\sigma$.
Since robot and object points enter the same average, a deviation of the object lowers the same four terms as a deviation of the body, and no separate object reward is needed.
The pelvis height term applies the same kernel to the difference between the simulated and reference pelvis heights with $\sigma = 0.3$\,m, which directly supervises the vertical placement of the body on stairs, curbs, and seats.
The regularization terms penalize the squared difference between consecutive actions, the violation of the joint position limits, the planar velocity of each foot while its contact force exceeds $1$\,N, and the squared acceleration of the ankle joints.
The survival term adds a constant bonus at every step before termination, so that the policy is rewarded for staying within the tracking threshold.

\textbf{Domain Randomization.}
Table~\ref{tab:dr} lists all randomized quantities.
The robot quantities model uncertainty in the contact properties of the links, the calibration of the joints, the mass distribution of the torso, and the payload at the hands.
External disturbances are applied every $1$--$3$\,s by adding random linear and angular velocities, drawn from the listed ranges, to the base of the robot.
In object interaction, the mass and inertia of the object are scaled by a common factor and its static and dynamic friction coefficients are resampled, so that the policy is exposed to a range of object dynamics rather than to a single model.
Uniform noise is further added to all actor inputs.

\textbf{Training.}
Table~\ref{tab:ppo} lists the PPO hyperparameters.
Each iteration collects $64$ steps from each of the $131{,}072$ parallel environments, about $8.4$M transitions in total.
These transitions are split into $64$ mini-batches of about $131$k transitions each and used for $2$ learning epochs.
The actor and the critic are updated by separate optimizers with their own learning rates.
After each update, both learning rates are divided by $1.5$ if the mean KL divergence between the old and new policies exceeds twice the target of $0.01$, and multiplied by $1.5$ if it falls below half of the target, within the range $[10^{-5}, 10^{-2}]$.
The clip sampling weights of Eq.~\eqref{eq:adaptive_sampling} are updated every $1{,}000$ iterations.

\begin{figure*}[t]
  \centering
  \includegraphics[width=\textwidth]{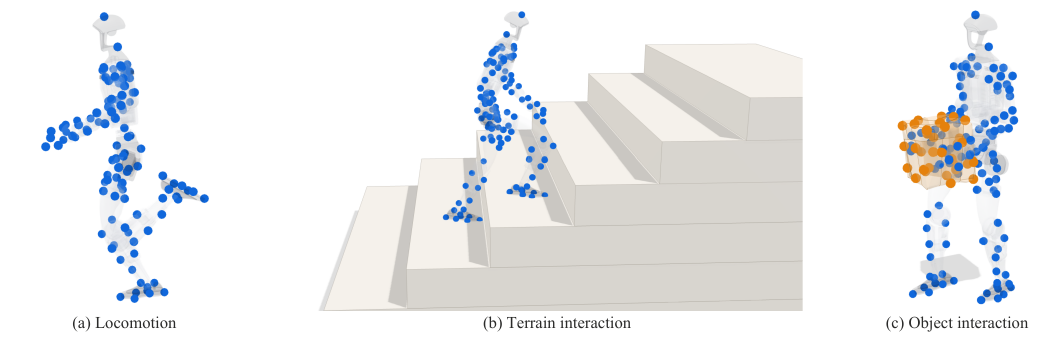}
  \caption{Point sets of the unified objective in the three settings. Blue: $112$ robot points, $8$ on each of $14$ tracked links. Orange: $32$ object points. Terrain is represented only as collision geometry.}
  \label{fig:pointset}
\end{figure*}

\textbf{Point Sets.}
Fig.~\ref{fig:pointset} shows the point sets of the unified objective in the three settings.
Eight points are sampled on each of the $14$ tracked robot links, which gives $112$ robot points, and $32$ points are sampled on the object in object interaction.
The points of each body are drawn once from its mesh by area-weighted surface sampling followed by farthest-point sampling, so that they cover the surface evenly, and they remain fixed in the body frame during training.
The position and velocity of each point follow Eq.~\eqref{eq:point_state}, and its orientation and angular velocity are those of its body.
Because the points lie on the surface rather than at the body origin, a rotation of a link or of the object also changes the positions of its points, and the position term therefore reflects errors in both placement and orientation.
The object points are evaluated on the simulated object, so that their error measures the effect of the robot on the object rather than the motion of the robot alone.
Terrain carries no points, since it is static and enters only as collision geometry.

\textbf{Contact Labels.}
The reference contact labels $\mathbf{c}_t$ are computed offline from the retargeted reference alone, without physics simulation.
In every reference frame, the G1 is placed at its reference pose, and each of the five regions is represented by the collision geometry of the robot model used in training, namely the pelvis sphere, the colliders of the three wrist links on each side, and the colliders of each ankle roll link.
The contact targets depend on the task.
In terrain interaction, they are the ground, modeled as a half-space at the reference ground height, and the triangle mesh of the terrain associated with the clip.
In object interaction, they are the ground and the collision mesh of the object at its reference pose in the same frame.
For each region and target, we compute the separation between the collision surface of the region and the surface of the target, which is set to zero when the two geometries overlap, with a query error below $0.5$\,mm.
A region is labeled as in contact with a target if this separation is at most $25$\,mm, and its label in $\mathbf{c}_t$ is the union over all targets.
The threshold tolerates small retargeting errors that leave a hand or a foot slightly above the surface it should touch, while remaining well below the size of the regions.
Clips in which any region penetrates a target by more than $3$\,cm are regarded as physically invalid and excluded from the labeled data.
The MotionBricks clips are labeled with the same procedure using their terrain scenes.
Locomotion clips are not labeled, since their contact input is disabled during training.

\begin{table*}[t]
  \centering
  \caption{Success rate (\%) on Locomotion and Terrain at different body-error thresholds $\tau$ (m), for all methods of Table~\ref{tab:main}. A clip succeeds if the global mean per-link position error stays below $\tau$ in every frame, and $\tau = 0.5$\,m is the threshold of Table~\ref{tab:main}. OmniContact is evaluated on Object only and is therefore omitted.}
  \label{tab:threshold_sweep}
  \small
  \setlength{\tabcolsep}{5pt}
  \begin{tabular}{l ccccc ccccc}
    \toprule
    & \multicolumn{5}{c}{Locomotion} & \multicolumn{5}{c}{Terrain} \\
    \cmidrule(lr){2-6} \cmidrule(lr){7-11}
    Method & 0.1 & 0.2 & 0.3 & 0.4 & 0.5 & 0.1 & 0.2 & 0.3 & 0.4 & 0.5 \\
    \midrule
    GMT~\cite{chen2025gmt}             & 21.8 & 31.5 & 39.2 & 44.9 & 50.3 & 0.0 & 0.0 & 0.0 & 0.0 & 0.0 \\
    TWIST~\cite{ze2025twist}           & 19.2 & 26.4 & 32.5 & 37.9 & 43.0 & 0.0 & 0.0 & 0.0 & 0.0 & 0.0 \\
    Any2Track~\cite{any2track}         & 0.3 & 0.6 & 0.9 & 1.5 & 2.2 & 0.0 & 0.0 & 0.0 & 0.0 & 0.0 \\
    Humanoid-GPT~\cite{humanoidgpt}    & 29.9 & 40.6 & 48.0 & 53.5 & 59.2 & 0.0 & 0.0 & 0.0 & 0.3 & 0.7 \\
    HoloMotion~\cite{holomotion}       & 29.5 & 51.6 & 62.1 & 69.7 & 77.1 & 0.0 & 0.0 & 0.3 & 0.8 & 1.8 \\
    \midrule
    SONIC~\cite{luo2025sonic}          & 39.7 & 67.6 & 80.0 & 85.9 & 90.1 & 0.1 & 0.8 & 1.3 & 1.5 & 2.4 \\
    BFM-Zero~\cite{li2025bfmzero}      & 21.6 & 33.3 & 44.2 & 52.4 & 58.6 & 0.0 & 0.0 & 0.0 & 0.0 & 0.0 \\
    ScaleBFM~\cite{zeng2026scalebfm}   & \textbf{61.9} & \textbf{92.5} & \textbf{96.3} & \textbf{97.0} & \textbf{99.4} & 0.1 & 3.8 & 8.0 & 9.8 & 10.4 \\
    \midrule
    Perceptive BFM~\cite{pmt}          & 0.0 & 0.1 & 0.4 & 0.7 & 1.3 & 0.0 & 0.0 & 0.0 & 0.0 & 0.0 \\
    NEXUS~\cite{nexus}                 & 40.3 & 65.6 & 79.3 & 86.7 & 91.2 & 0.0 & 0.3 & 2.0 & 4.8 & 7.7 \\
    ViBe~\cite{vibe}                   & 17.5 & 32.8 & 43.5 & 51.9 & 58.6 & 1.2 & 11.9 & 27.7 & 42.7 & 54.3 \\
    \midrule
    \textbf{ExtendBFM (Ours)}          & 57.5 & 89.4 & 95.6 & 96.6 & 98.8 & \textbf{62.1} & \textbf{91.5} & \textbf{97.5} & \textbf{98.4} & \textbf{98.5} \\
    \bottomrule
  \end{tabular}
\end{table*}

\subsection{Evaluation Details}
\label{app:evaluation}

\textbf{Evaluation Suites.}
\emph{Locomotion} consists of $10{,}000$ clips sampled from BONES-SEED~\cite{bones2026seed}.
\emph{Terrain} consists of the scene-interaction clips of the held-out validation split, excluding the MotionBricks clips: $622$ and $498$ clips of stair ascent and descent from two stair families, $160$ curb clips, $86$ slope clips, and $5$ robot-terrain clips.
Each clip is paired with its terrain mesh in the world frame, which is instantiated as static collision geometry.
\emph{Object} consists of the $365$ box-carrying clips of the OmniRetarget test split.
The box is built as in OmniRetarget from its mesh at a density of $50$\,kg/m$^3$, which yields a mass of $1.68$\,kg, with a convex collision hull and a friction coefficient of $1$.
Because these clips carry no contact annotation, we annotate them by kinematic replay: the robot and the box are placed at their reference poses in every frame, and a region is labeled as in contact if its geometry lies within $2.5$\,cm of the box or the ground.
In $54$ of the $365$ clips, the hands never touch the box in the reference, and these clips are kept as published.
For all suites, the reference body poses are recomputed by forward kinematics of the shared robot model.

\textbf{Baselines.}
Every baseline is evaluated with its publicly released G1 checkpoint and its own observation construction, action scaling, and PD gains, ported from its released inference or deployment code, and only the physics is replaced by the shared evaluator.
We use the following checkpoints and interfaces.
\begin{itemize}
  \item \emph{GMT} and \emph{TWIST}: the references are processed by GMT's motion library as in their native MuJoCo evaluators. Joints that a policy does not command (the wrists of GMT, the wrist pitch and yaw of TWIST) are held at $0$\,rad.
  \item \emph{Any2Track}: the released LAFAN1 generalist (v2), with the observation and residual action of its native MuJoCo player.
  \item \emph{Humanoid-GPT}: the default non-privileged checkpoint, with the reference converted to keypoints by the repository's own converter.
  \item \emph{HoloMotion}: the released v1.4.0 model, with the observation of its sim-to-real adapter, whereas v2.0.0 is excluded because its observation code is not public.
  \item \emph{SONIC} and \emph{ScaleBFM}: driven through their released policy code, with ScaleBFM in its whole-body control mode.
  \item \emph{BFM-Zero}: the latent command is inferred from the reference with its backward map, as in the released inference tutorial.
  \item \emph{Perceptive BFM}: its distilled height-map policy, with the height scan computed from the terrain of the scene. On Locomotion and Object, the scan sees only the ground plane.
  \item \emph{NEXUS}: its depth image is rendered in the scene from the head camera of the released configuration, without noise.
  \item \emph{ViBe}: the released perceptive-walking checkpoint (PerLoco-Grail), with RGB images rendered in our scenes from its torso-mounted camera.
  \item \emph{OmniContact}: it observes the simulated object state, and its contact-phase input is built from our reference contact labels (hands: wrist--object, feet: foot--object).
\end{itemize}

\textbf{Contact-Label Errors.}
The corruptions are applied only to the contact input of the policy, whereas success is evaluated against the clean labels.
For a time shift $\Delta$, the labels given at time $t$ are those of the reference at $t - \Delta$, clamped to the clip, so that positive shifts deliver the labels late. The validity mask is computed from the true time and is unchanged.
For segment dropout, every maximal run of contact frames of each of the five regions is removed independently with probability $p$, using a random seed fixed per clip, so that all runs see the same corrupted labels.
The removed frames remain marked as valid, i.e., the policy is commanded not to make contact there.

\begin{table}[t]
  \centering
  \caption{Flow-matching planners. Data are given for stair ascent / stair descent / slope.}
  \label{tab:planner}
  \footnotesize
  \setlength{\tabcolsep}{4pt}
  \begin{tabular}{ll}
    \toprule
    Item & Value \\
    \midrule
    Proprioceptive input & $1$\,s at $50$\,Hz ($51$ frames) \\
    Depth input & $1$\,s at $10$\,Hz ($11$ frames), $18\times32$ \\
    Output & $1$\,s ($51$ frames) of Sparse-6 targets \\
    & and five contact labels \\
    Output frame & head camera at capture time \\
    Network & transformer, $4$ blocks, width $512$, \\
    & $8$ heads, feed-forward width $2048$ \\
    Objective & flow matching + contact BCE (weight $0.1$) \\
    Optimizer & AdamW, lr $10^{-4}$, weight decay $0.01$ \\
    Schedule & $1{,}000$ warm-up steps, cosine decay \\
    & to $1\%$, $100{,}000$ steps \\
    Batch size / EMA decay & $128$ / $0.999$ \\
    Gradient clipping & $1.0$ \\
    Depth augmentation & noise ($\sigma = 5$\,mm), pixel dropout ($1\%$), \\
    & block dropout ($10\%$) \\
    Motions (train / validation) & $128$ / $32$ per terrain \\
    Rollouts (train) & $384$ / $381$ / $384$ \\
    Windows (train) & $27{,}673$ / $26{,}225$ / $30{,}621$ \\
    Windows (validation) & $6{,}495$ / $7{,}197$ / $7{,}680$ \\
    Sampling & $10$ Euler steps \\
    Replanning interval & $0.2$\,s ($10$ control steps) \\
    Real-time chunking & $16$ fixed frames, $10$-frame blend \\
    \bottomrule
  \end{tabular}
\end{table}

\subsection{Flow-Matching Planner}
\label{app:planner}

Table~\ref{tab:planner} summarizes the planners used for closed-loop generation (Sec.~\ref{sec:exp_deploy}).
We train one planner per terrain type, with the same architecture and hyperparameters.
The training data of each planner are rollouts of the pretrained BFM on terrain-interaction motions of the corresponding category: stair motions that ascend by at least $0.2$\,m for stair ascent, stair motions that descend by at least $0.2$\,m for stair descent, and slope motions.
For each terrain type, we select $128$ training and $32$ validation motions, whose source groups, scenes, and terrain meshes are disjoint, and the validation motions are also excluded from the training corpus of the BFM.
Each motion is executed under three domain randomization profiles of increasing strength, which randomize friction (static friction up to $[0.4, 1.5]$), restitution (up to $0.2$), joint offsets (up to $0.01$\,rad), the center of mass (up to $2$\,cm), and the hand mass (up to $+0.5$\,kg), and apply velocity pushes of up to $0.3$\,m/s and $0.3$\,rad/s.
We keep only data in which the maximum tracking error of the active points stays below $0.5$\,m and the root tilt below $0.9$\,rad, and extract training windows with a stride of $5$ frames.
The egocentric depth is rendered from a simulated stereo camera with a baseline of $5$\,cm and a valid range of $0.05$--$5$\,m, using the actual body pose at each depth frame so that the robot's own body occludes the view, and is augmented during training.

\begin{figure*}[t]
  \centering
  \includegraphics[width=\textwidth]{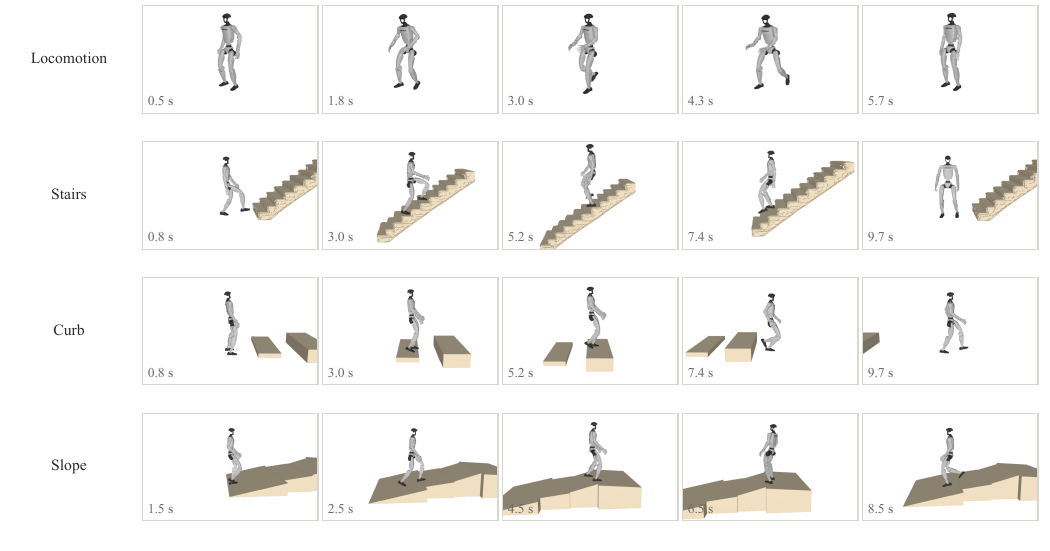}
  \caption{ExtendBFM in the shared evaluator on a Locomotion clip and on Terrain clips with stairs, a curb, and a slope of about $20^\circ$. The time of each frame is given in its lower left corner.}
  \label{fig:sim_gallery}
\end{figure*}

\begin{figure*}[t]
  \centering
  \includegraphics[width=\textwidth]{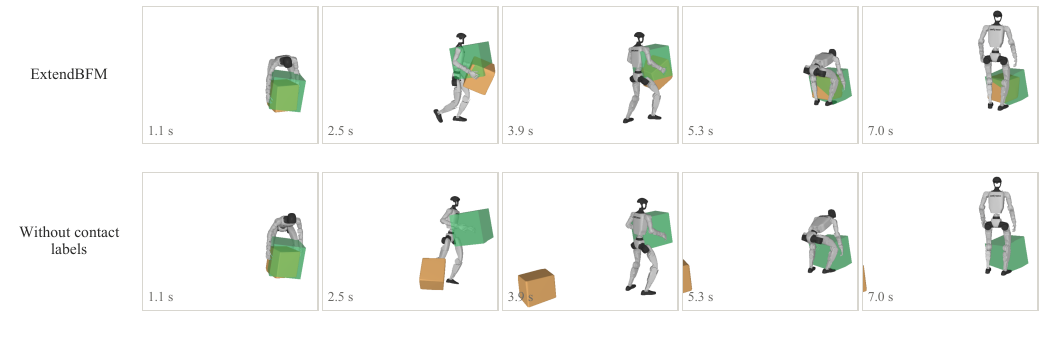}
  \caption{The same Object clip executed by ExtendBFM and by the model trained without contact labels. Green box: reference pose of the box. Without contact labels, the box is released during the carry and the clip fails the hand-contact criterion.}
  \label{fig:contact_strip}
\end{figure*}

\subsection{Planner Evaluation}
\label{app:planner_eval}

Each episode initializes the robot at the first frame of a validation motion on its terrain mesh.
For the first $50$ control steps ($1$\,s), the BFM holds the initial pose while the observation history of the planner fills. Afterwards, the BFM receives only planned targets.
Episodes last at most $1{,}250$ control steps ($25$\,s) and use nominal physics, without domain randomization, observation noise, or pushes.
Some stair meshes of the corpus are open surfaces that MuJoCo cannot collide with directly. For these, we rebuild the collision geometry as a height-field box decomposition with $1$\,cm cells, rounding heights up by at most $5$\,mm, and the remaining meshes are decomposed into exact convex parts.

The goal of each episode is the terminal support region of its source motion. For stairs, it is the visible flat support at or beyond the final tread of the source, at or above its level for ascent and at or below it for descent. For slopes, it is the support around the highest point reached by the source or, for motions that cross only a low ramp, a $1$\,m strip on flat ground beyond it.
Every source motion, replayed kinematically, satisfies its own goal.
An episode succeeds once the pelvis has crossed the middle of the terrain and the pelvis and both feet are on the goal region, with both feet in contact and within $8$\,cm of its surface and a torso tilt below $45^\circ$, for $0.1$\,s.
It fails if the pelvis leaves the lateral extent of the terrain, defined as the mesh width reduced by $0.1$\,m on each side, or travels more than $0.8$\,m beyond the start, the terrain, or the goal, and it is a fall if, for $0.12$\,s, the pelvis is less than $0.35$\,m above the ground, the torso tilt exceeds $75^\circ$, or a forbidden body contacts the scene.
Of the $70$ failed episodes, $56$ leave the terrain laterally or overshoot it, $11$ stall before the goal, $6$ because the planner stops advancing and $5$ because the robot never reaches the terrain, and $3$ time out, while none falls, consistent with the zero fall rate in Table~\ref{tab:planner_eval}.

\begin{figure*}[t]
  \centering
  \includegraphics[width=\textwidth]{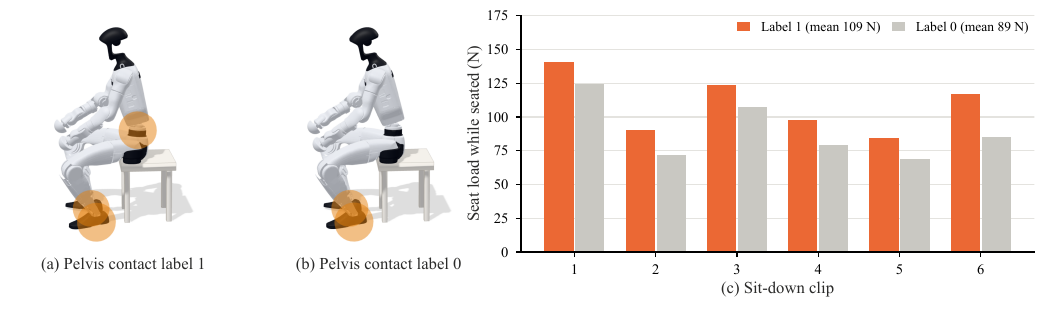}
  \caption{Effect of the pelvis contact label. (a, b) The same sit-down reference executed with the pelvis label at its annotated value and set to zero. Orange: regions labeled as in contact. (c) Mean pelvis contact force on the seat while the reference pelvis is seated, for six sit-down clips.}
  \label{fig:pelvis_flip}
\end{figure*}

\begin{figure*}[t]
  \centering
  \includegraphics[width=\textwidth]{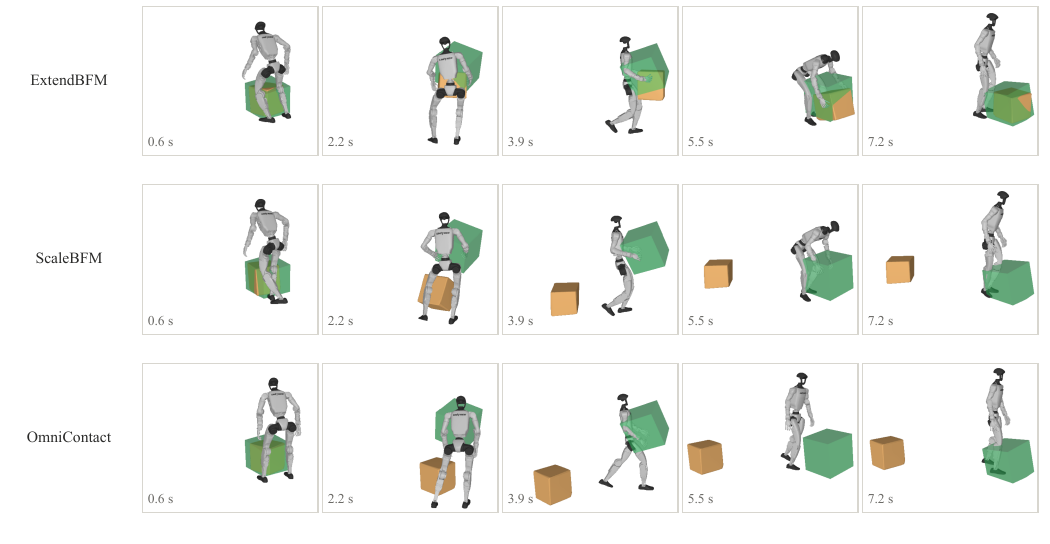}
  \vspace{-6mm}
  \caption{The same Object clip executed by ExtendBFM, ScaleBFM, and OmniContact. Green box: reference pose of the box.}
  \vspace{-3mm}
  \label{fig:baselines_strip}
\end{figure*}

\begin{table}[t]
  \centering
  \caption{Success rate (\%) on Terrain by terrain type, for all methods of Table~\ref{tab:main}. The numbers of clips are given in parentheses. Climb denotes the five robot-terrain clips of OmniRetarget, a single climbing motion whose terrain height is scaled by $0.8$ to $1.2$. OmniContact is evaluated on Object only and is therefore omitted.}
  \label{tab:terrain_breakdown}
  \small
  \setlength{\tabcolsep}{2.6pt}
  \resizebox{\linewidth}{!}{%
  \begin{tabular}{l cccccc}
    \toprule
    & \multicolumn{2}{c}{Stairs} & & & & \\
    \cmidrule(lr){2-3}
    Method & Family 1 & Family 2 & Curb & Slope & Climb & All \\
    & (622) & (498) & (160) & (86) & (5) & (1{,}371) \\
    \midrule
    GMT~\cite{chen2025gmt}               & 0.0 & 0.0 & 0.0 & 0.0 & 0.0 & 0.0 \\
    TWIST~\cite{ze2025twist}             & 0.0 & 0.0 & 0.0 & 0.0 & 0.0 & 0.0 \\
    Any2Track~\cite{any2track}           & 0.0 & 0.0 & 0.0 & 0.0 & 0.0 & 0.0 \\
    Humanoid-GPT~\cite{humanoidgpt}      & 0.2 & 0.0 & 1.2 & 7.0 & 0.0 & 0.7 \\
    HoloMotion~\cite{holomotion}         & 0.5 & 0.6 & 1.2 & 18.6 & 0.0 & 1.8 \\
    \midrule
    SONIC~\cite{luo2025sonic}            & 1.1 & 0.0 & 1.2 & 27.9 & 0.0 & 2.4 \\
    BFM-Zero~\cite{li2025bfmzero}        & 0.0 & 0.0 & 0.0 & 0.0 & 0.0 & 0.0 \\
    ScaleBFM~\cite{zeng2026scalebfm}     & 5.6 & 3.4 & 5.6 & 95.3 & 0.0 & 10.4 \\
    \midrule
    Perceptive BFM~\cite{pmt}            & 0.0 & 0.0 & 0.0 & 0.0 & 0.0 & 0.0 \\
    NEXUS~\cite{nexus}                   & 0.8 & 1.4 & 21.2 & 68.6 & 0.0 & 7.7 \\
    ViBe~\cite{vibe}                     & 33.0 & 65.5 & 85.0 & 90.7 & 0.0 & 54.3 \\
    \midrule
    \textbf{ExtendBFM (Ours)}            & \textbf{98.1} & \textbf{99.6} & \textbf{96.2} & \textbf{100.0} & \textbf{100.0} & \textbf{98.5} \\
    \bottomrule
  \end{tabular}}
\end{table}

\subsection{Additional Results}
\label{app:results}

\textbf{Sensitivity to the success threshold.}
Table~\ref{tab:threshold_sweep} reports the success rate of every method at each body-error threshold shown in Fig.~\ref{fig:threshold_sweep}.
Tightening the threshold from $0.5$ to $0.1$\,m lowers the success rate of every method.
On Locomotion, ScaleBFM and ExtendBFM remain the two strongest methods at every threshold, and their gap is largest at $\tau = 0.1$\,m, with $61.9\%$ against $57.5\%$, and below one point from $\tau = 0.3$\,m onward.
The next strongest methods, NEXUS and SONIC, fall from about $90\%$ to about $40\%$ over the same range.
On Terrain, ExtendBFM still succeeds on $62.1\%$ of the clips at $\tau = 0.1$\,m and on $97.5\%$ at $\tau = 0.3$\,m, whereas no baseline exceeds $1.2\%$ at $\tau = 0.1$\,m.
ExtendBFM therefore not only completes the terrain clips but also follows the scene-aligned reference closely.

\textbf{Results by terrain type.}
Table~\ref{tab:terrain_breakdown} reports the success rate on Terrain for each terrain type.
Slopes are the easiest type for every method, since they resemble flat ground, and the baselines that succeed on Terrain do so mostly on slopes.
ScaleBFM, for example, reaches $95.3\%$ on slopes but at most $5.6\%$ on stairs and curbs.
ViBe, which observes RGB images, is the strongest baseline on stairs and curbs, with $33.0\%$ and $65.5\%$ on the two stair families and $85.0\%$ on curbs.
ExtendBFM reaches at least $96.2\%$ on every terrain type.

\textbf{Qualitative results.}
Fig.~\ref{fig:sim_gallery} shows ExtendBFM on clips of the Locomotion and Terrain suites in the shared evaluator.

\begin{figure*}[t]
  \centering
  \includegraphics[width=\textwidth]{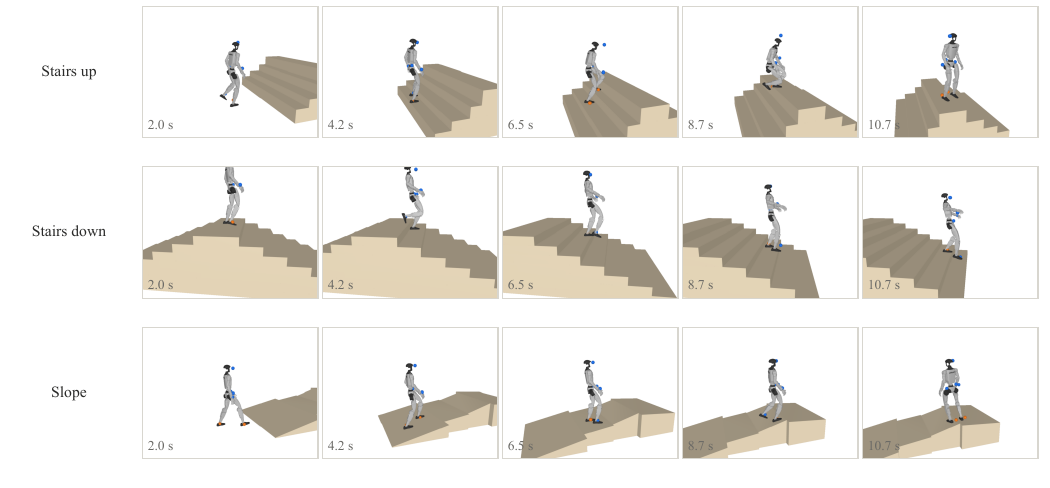}
  \caption{Closed-loop episodes of the flow-matching planner driving the frozen BFM. Spheres: Sparse-6 targets generated by the planner at that time, in orange where the generated contact label is on.}
  \label{fig:planner_strip}
\end{figure*}

\textbf{Effect of the contact labels.}
Fig.~\ref{fig:contact_strip} compares ExtendBFM with the model trained without contact labels on the same Object clip.
Both keep the body close to the reference, but without contact labels the hands release the box during the carry, and the box ends $2.08$\,m from its reference position, against $0.05$\,m for ExtendBFM.
Fig.~\ref{fig:pelvis_flip} isolates the effect of a single label.
For six sit-down clips, ExtendBFM executes the same reference once with the annotated contact labels and once with the pelvis label set to zero, while all other labels remain unchanged.
The posture is nearly identical, but the seat carries $109$\,N on average while the reference pelvis is seated with the label and $89$\,N without it, and the load is lower without the label in every clip.
The contact labels therefore change how the robot interacts with its surroundings, not only where its body goes.

\textbf{Comparison on object interaction.}
Fig.~\ref{fig:baselines_strip} shows one Object clip executed by ExtendBFM, ScaleBFM, and OmniContact.
All three keep the body within the success threshold, but ScaleBFM and OmniContact lose the box during the carry and fail the hand-contact criterion, whereas ExtendBFM carries the box along its reference trajectory.

\textbf{Closed-loop planner.}
Fig.~\ref{fig:planner_strip} shows one episode of the planner and the frozen BFM for each terrain, together with the Sparse-6 targets generated by the planner.
On slopes, $28$ of the $36$ failed episodes leave the terrain laterally and the remaining $8$ travel beyond it, whereas on stairs the failures are spread over leaving the terrain, stalling, and timing out.

\end{document}